\documentclass{article} %
\usepackage{iclr2027_conference,times}

\usepackage{amsmath,amsfonts,bm}

\def\eqref#1{equation~\ref{#1}}

\def\1{\bm{1}}

\DeclareMathAlphabet{\mathsfit}{\encodingdefault}{\sfdefault}{m}{sl}
\SetMathAlphabet{\mathsfit}{bold}{\encodingdefault}{\sfdefault}{bx}{n}

\usepackage{hyperref}
\usepackage{url}
\usepackage{algorithm}
\usepackage{algorithmic}

\usepackage{amsmath}
\usepackage{multirow}
\usepackage{subcaption}
\usepackage{amssymb}
\usepackage{booktabs}
\usepackage{graphicx}
\usepackage{wrapfig}
\newcommand\revised[1]{{\color{black}#1}}

\title{Learning Canonical Representations for Rotation-Invariant and Unified 3D Anomaly Detection}

\author{Geonu Lee$^{1}$ \quad Kimin Yun$^{2}$ \quad YoungJoon Yoo$^{1,3}$\thanks{Corresponding author.} \\
$^{1}$SNUAILAB \quad \\
$^{2}$Electronics and Telecommunications Research Institute \\
$^{3}$Chung-Ang University \\
\texttt{geonu.lee@snuailab.ai, kimin.yun@etri.re.kr, yjyoo3312@cau.ac.kr}
}

\iclrfinalcopy %
\begin{document}

\maketitle

\begin{abstract}
3D anomaly detection is critical in industrial manufacturing because defects are defined by surface geometry that 2D inspection often misses.
In practice, a single inspection pipeline covers many object categories, and the objects arrive in arbitrary poses.
Recent unified methods train a single model for many categories, but they assume a fixed input pose and build on backbones pre-trained on external shape data.
Methods that address rotation align each test sample to a reference, which is costly and does not carry over to the unified setting.
Our key idea is to canonicalize before scoring, so that local geometry no longer carries the object pose.
The canonicalizer must therefore keep the canonical frame unchanged when a defect is present and consistent across samples of the same category. 
We present a framework that learns \textbf{C}anonical representations for \textbf{R}otation-invariant and \textbf{U}nified 3D anomaly detection (\textbf{CRU3D-AD}), which meets both conditions with an \mbox{SO(3)}-equivariant canonicalizer trained under a pairing loss and a prototype loss.
The canonicalizer is then frozen while a feature extractor, a geometry-aware local attention module, and a point-wise scorer are trained on synthetically generated defects, using no external pre-training and no memory bank.
Experiments on Real3D-AD and Anomaly-ShapeNet show the best point-level localization among unified methods on both datasets, with competitive object-level detection.
Code is available at \url{https://github.com/Geonu-Lee/CRU3D-AD}.
\end{abstract}

\section{Introduction}
\label{sec:intro}

Detecting anomalies in 3D point clouds is a critical capability for automated industrial inspection, where defects frequently appear as localized geometric deviations such as dents, bulges, cracks, or missing parts~\citep{wang2023multimodal, horwitz2023back, liu2023real3d, li2024towards}.
While 2D visual inspection is widely deployed~\citep{roth2022towards, liu2023simplenet, you2022unified, zhou2024anomalyclip,kim2026ted}, it can miss subtle structural failures because planar projection discards depth cues and reduces rich surface geometry to appearance.
Point clouds preserve explicit 3D structure and enable direct reasoning about local shape and neighborhood relations, which is essential for precise defect localization.

\begin{figure}[t]
    \vspace{-1.5em}
    \centering
    \begin{subfigure}{0.48\linewidth}
        \centering
        \includegraphics[width=\linewidth]{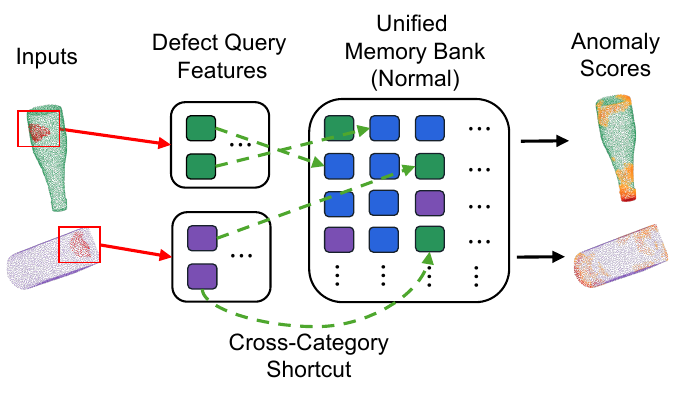}
        \caption{Memory bank-based unified detection.}
        \label{fig:figure1a}
    \end{subfigure}
    \hfill
    \begin{subfigure}[b]{0.48\linewidth}
        \centering
        \raisebox{10mm}{\includegraphics[width=\linewidth]{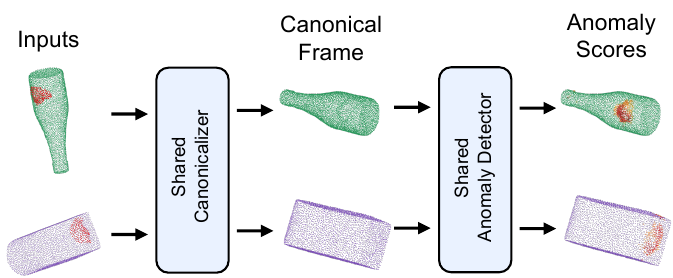}}
        \caption{CRU3D-AD (ours).}
        \label{fig:figure1b}
    \end{subfigure}
    \caption{Cross-category retrieval versus scoring in a canonical frame.
    (a) A unified memory bank holds normal features from every category, so a defect query can match a normal feature of an unrelated category and receive a low anomaly score.
    (b) CRU3D-AD maps every input into a canonical frame with a shared canonicalizer, and a shared anomaly detector scores each point in that frame without retrieval.
    Ground-truth anomalous points are shown in red.
    The boxes in (a) mark the defect region used as the query.}
    \label{fig:figure1}
    \vspace{-1.8em}
\end{figure}

One inspection pipeline is expected to cover many object categories, and the objects arrive in arbitrary poses.
\emph{Unified} 3D anomaly detection addresses the first with a single model~\citep{cheng2025mc3d, kim2026semantically}, replacing a separate detector per category and scoring every input under a common rule.
Rotation has been treated in a separate line of work~\citep{zheng2025bridging, yu2025registration}, and no method so far handles both.

Most 3D anomaly detection methods are single-category models that build a memory bank of normal features and score a test point by its distance to the nearest normal neighbor~\citep{horwitz2023back, wang2023multimodal, cao2024complementary, yu2025registration}.
That distance is informative only while the nearest normal neighbor is a comparable structure; this no longer holds once all categories are pooled (Figure~\ref{fig:figure1a}).
Categories differ in their local geometric statistics, so anomalous regions often match normal features from unrelated categories.
Rotation-invariant features do not prevent this. In the unified setting, Reg2Inv~\citep{yu2025registration} matches 1,216 defect query points of bowl0 to normal features of helmet3 and 1,021 points of bucket0 to vase1 (Figure~\ref{fig:reg2inv_cross} in Appendix).

To handle pose variation, \revised{Reg3D-AD~\citep{liu2023real3d},} PASDF~\citep{zheng2025bridging}, and Reg2Inv~\citep{yu2025registration} register each test scan to a reference of its own category.
The category must therefore be known at test time, and each model is trained and deployed for that category alone.
Registration is also iterative, so its latency depends on the input, as in the FPFH, RANSAC~\citep{bolles1981ransac}, and ICP~\citep{besl1992method} stack used in PASDF.
In contrast, MC3D-AD~\citep{cheng2025mc3d} and SeDiR~\citep{kim2026semantically} share one reconstruction model across all categories.
Both, however, build on a backbone pre-trained on external shape data and include no mechanism for arbitrary input poses.

To address these limitations, we propose CRU3D-AD, a framework that learns \textbf{C}anonical representations for \textbf{R}otation-invariant and \textbf{U}nified 3D anomaly detection across diverse object categories.
Our key idea is to canonicalize before scoring, so that local geometry no longer carries the object pose (Figure~\ref{fig:figure1b}).
Such canonicalization has proven effective for point cloud classification and segmentation~\citep{kaba2023equivariance}.
Anomaly detection, however, puts two conditions on the frame that recognition does not.
The frame must not move when the input contains a defect, because a defect-dependent frame displaces every point and hides the true defect among those shifts.
It also needs to be consistent across samples of the same category, because the scorer compares new samples against normal geometry learned in that frame.
We design a canonicalizer with \mbox{SO(3)}-equivariant operations~\citep{deng2021vector}, so that its features rotate with the input and every orientation of a shape maps to the same canonical output.
We then enforce the two conditions with a pairing loss that holds the frame fixed between a normal shape and its defective copy, and a prototype loss that pulls samples of one category together.

We then freeze the canonicalizer so that the frame cannot drift while the detector is trained on canonical geometry.
Canonicalization removes the pose, but a defect is still a local deviation.
Global self-attention aggregates over all points regardless of distance, which flattens the response of such a deviation.
We therefore use geometry-aware local attention over $k$-nearest neighbors with relative positional embeddings~\citep{zhao2021point}, and a lightweight MLP predicts a score per point.
Because no real defects are available for training, we synthesize bulges, dents, and scratches on normal shapes and train the scorer to separate perturbed points from the rest.
On Real3D-AD and Anomaly-ShapeNet, CRU3D-AD achieves the best point-level localization among unified methods while remaining competitive at object level.
It is also lightweight in practice, and we report efficiency measurements in the supplementary material.

To summarize, our contribution is fourfold:
\begin{itemize}
    \item We present CRU3D-AD, a unified framework that couples learned canonicalization with shared point-wise scoring, handling arbitrary input poses and multiple categories with a single network that needs no \revised{category label at test time,} memory-bank retrieval, or external pre-training.
    \item We train the canonicalizer with a pairing loss and a prototype loss so that the estimated canonical frame remains stable when inputs contain defects and consistent across samples of the same category.    
    \item We introduce a geometry-aware local attention scoring head with relative positional embeddings that refines canonical features to preserve sharp, localized anomaly evidence.
    \item  We develop a self-supervised training scheme that dynamically synthesizes structured defect operators from normal point clouds, enabling point-wise scoring without real anomalous samples.
\end{itemize}

\section{Related Work}
\label{sec:related}

\subsection{2D Anomaly Detection}

Anomaly detection in 2D established the paradigms that carry over to 3D, namely embedding distance to a nominal distribution~\citep{roth2022towards, defard2021padim}, pixel-level reconstruction error~\citep{zavrtanik2021draem, zavrtanik2021reconstruction}, and discriminators trained on synthetic defects~\citep{liu2023simplenet}. UniAD~\citep{you2022unified} relaxed the single-category assumption and CLIP-based methods~\citep{jeong2023winclip, zhou2024anomalyclip, cao2024adaclip, huang2024adapting,na2025fastadnet,tae2026revealing,kim2026ted} extended it to zero- and few-shot detection, but these pipelines operate on a fixed image grid rather than on unaligned 3D geometry.

\subsection{3D Anomaly Detection}

M3DM~\citep{wang2023multimodal} builds a multimodal memory bank from PointMAE~\citep{pang2023masked} and Vision Transformer~\citep{caron2021emerging, dosovitskiy2021image} features, and BTF~\citep{horwitz2023back} pairs handcrafted FPFH descriptors with raw coordinates.
Group3AD~\citep{zhu2024towards} structures feature clusters by group-level contrastive learning, ISMP~\citep{liang2025look} adds internal projection slices, and CPMF~\citep{cao2024complementary} renders multi-view images for 2D features.
\revised{PO3AD~\citep{ye2025po3ad} and HPPF~\citep{kang2026hierarchical} train one model per category on pseudo-anomalies synthesized on normal shapes, regressing per-point offsets toward the normal surface, and HPPF also keeps a codebook of normal patch features.
Our scorer instead separates normal and synthesized defect points with a margin, and a single model serves all categories.}
A further challenge is rotation, which methods address either by invariant features or by explicit alignment.
Reg3D-AD~\citep{liu2023real3d} registers each test sample to a nominal reference before memory-bank scoring, Reg2Inv~\citep{yu2025registration} folds registration objectives into feature learning, and PASDF~\citep{zheng2025bridging} pairs pose alignment with a pose-aware signed distance field~\citep{park2019deepsdf}.
Iterative alignment is costly at multi-category scale, and memory-bank scoring collides across categories.
Unified reconstruction replaces the bank: MC3D-AD~\citep{cheng2025mc3d} reconstructs group tokens with a shared encoder--decoder, and SeDiR~\citep{kim2026semantically} conditions reconstruction on a disentangled category identity.
Neither aligns the input, however, so both remain tied to the pose of the test scan.
We therefore enforce a shared canonical frame so that unified scoring becomes independent of the input pose.

\subsection{Rotation-Equivariant Representation}

Vector Neurons~\citep{deng2021vector} represent each feature as a set of 3D vectors instead of scalars.
Standard operations such as linear layers, nonlinearities, and pooling are redefined so that a rotation applied to the input propagates to the features by the same rotation.
As a result, the network maps rotated inputs to consistently rotated representations, which removes the need for external pre-training or explicit pose labels.
A canonical rotation frame can then be regressed from these equivariant features and used to align the input.
We adopt this equivariant formulation to build our canonicalizer.
\revised{ConDor~\citep{sajnani2022condor} is a self-supervised canonicalization method that trains one model per category to reconstruct each shape from its canonical form and to keep partial shapes consistent with their full shapes.
Our canonicalizer is instead a single model for all categories, and its pairing and prototype losses keep the frame stable under defects and consistent across samples of a category.}

\section{Methodology}
\label{sec:method}

\subsection{Geometric Setup and Overview}
\begin{figure*}[t]
    \centering
    \includegraphics[width=\linewidth]{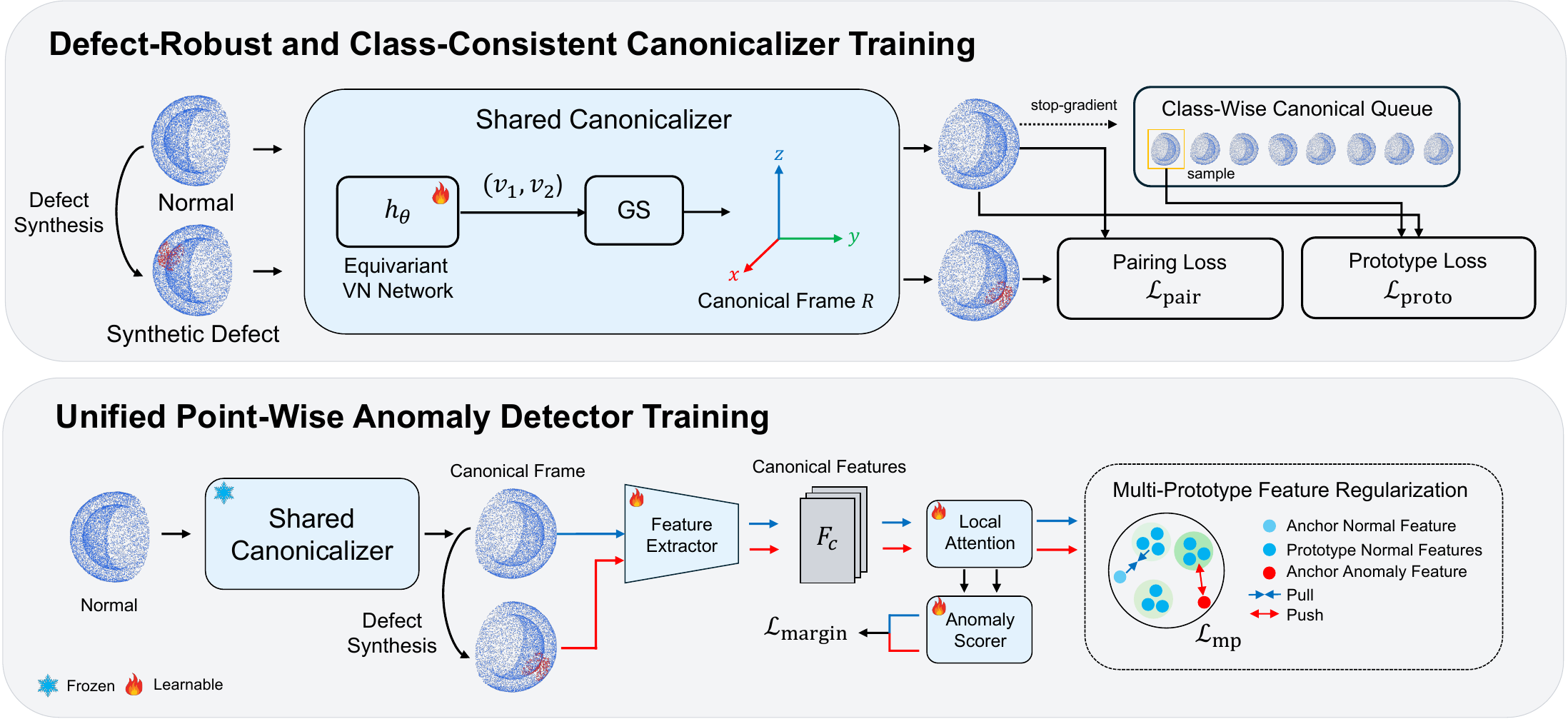}
    \caption{Overview architecture of the proposed CRU3D-AD.}
    \label{fig:architecture}
\end{figure*}

We are given an unaligned point cloud $P=\{p_i\}_{i=1}^N \in \mathbb{R}^{N \times 3}$ (optionally with normals $n_i$ for training-time synthesis).
The core challenge in \emph{unified} 3D anomaly detection is to produce anomaly scores that remain comparable across categories while being stable under arbitrary object rotations.
We address this by predicting a \emph{canonical chart} in $SO(3)$ for each input shape and then performing anomaly scoring in the aligned canonical space.
Figure~\ref{fig:architecture} summarizes CRU3D-AD.
Given an unaligned input point cloud, we first apply an equivariant canonicalizer that maps the input to a shared canonical space.
A feature extractor then produces dense canonical features, which a geometry-aware \emph{local} attention module~\citep{zhao2021point} with relative positional embeddings refines into point-wise representations.
Finally, a lightweight point-wise MLP predicts anomalies.
We train the canonicalizer on normal shapes and their synthetically defective copies, then freeze it to keep the canonical space fixed while the feature extractor, the local attention module, and the scorer are trained on the same synthetic defects.

\subsection{Canonical Alignment}
Extracting consistent features across diverse object categories requires representing unaligned inputs in a shared canonical space.
We learn an equivariant canonicalizer mapping, and train it to remain reliable under defects and consistent across samples of the same category.

\subsubsection{Equivariant canonicalization}
We define a canonicalizer $R(\cdot)$ that takes a point cloud and outputs the rotation aligning it to the canonical frame.
An encoder $h_{\theta}$ built on \mbox{SO(3)}-equivariant Vector Neuron layers~\citep{deng2021vector} maps the input $P$ to two equivariant vectors $v_1, v_2 \in \mathbb{R}^{3}$, a Gram--Schmidt step $\mathrm{GS}(\cdot)$ turns into a rotation~\citep{zhou2019continuity}:
\begin{equation}
    (v_1, v_2) = h_{\theta}(P), \qquad R(P) = \mathrm{GS}(v_1, v_2) \in SO(3).
\end{equation}
The canonical point cloud is obtained by centering and rotating the input:
\begin{equation}
    \tilde{P} = (P - c)\,R(P), \qquad c = \frac{1}{N}\sum_{i} p_i.
\end{equation}
Since $h_{\theta}$ is equivariant, the canonicalizer satisfies $R(PQ) = Q^{\top} R(P)$ for any $Q \in SO(3)$.
Together with centering, this maps every orientation of a shape to the same canonical frame, making $\tilde{P}$ invariant to the input orientation.

\subsubsection{Defect-robust and class-consistent alignment}
Equivariance fixes a canonical frame for each shape, but two gaps remain.
A defect can shift the predicted frame, and two shapes of the same category need not share a common one.
We close both gaps with two objectives, applied under random \mbox{SO(3)} augmentation.
Both are Chamfer distances~\citep{fan2017point} between canonicalized point sets, a standard measure of point-set overlap that we minimize to drive the two clouds into the same pose.
For defect robustness, we pair each normal shape $P$ with a defective copy $P'$ and its defect mask $m$, both produced by our synthetic anomaly generation.
We describe this procedure in detail later, as part of our self-supervised training strategy.
After canonicalizing both, we match the normal shape to the non-defect points of the copy:
\begin{equation}
    \mathcal{L}_{\text{pair}} = \mathrm{Chamfer}(\tilde{P},\, \{\tilde{p}'_j : m_j = 0\}).
\end{equation}
Aligning only the shared geometry keeps the injected defect from perturbing the frame.
For class consistency, we keep a canonical prototype $\bar{P}$ per category in memory and pull each canonicalized shape toward this stop-gradient target:
\begin{equation}
    \mathcal{L}_{\text{proto}} = \mathrm{Chamfer}(\tilde{P},\, \bar{P}).
\end{equation}
This anchors the shapes of a category to a common frame.
The canonicalizer is trained with the combined objective
\begin{equation}
    \mathcal{L} = \lambda_{\text{pair}}\mathcal{L}_{\text{pair}} + \lambda_{\text{proto}}\mathcal{L}_{\text{proto}},
\end{equation}
and is then frozen for the detection stage.

\subsubsection{Canonical feature extraction}
With the canonicalizer frozen, we train a DGCNN~\citep{wang2019dynamic} feature extractor $g_{\phi}$ on the canonical point cloud $\tilde{P}$.
It aggregates features over each point's local $k$-nearest-neighbor graph, yielding a dense feature map:
\begin{equation}
    F_c = g_{\phi}(\tilde{P}) \in \mathbb{R}^{N \times C}.
\end{equation}
These canonical features serve as the input to the subsequent topology-aware aggregation.

\subsection{Geometry-Aware Local Attention}
Many anomaly patterns in 3D inspection are spatially localized, so global self-attention~\citep{guo2021pct, vaswani2017attention} can be inefficient and may dilute localized evidence, as the attention maps in the supplementary material show.
We therefore perform \emph{local} attention over $k$-nearest-neighbor graphs and inject explicit 3D geometry via relative positional embeddings~\citep{zhao2021point}.
Given $\tilde{P} \in \mathbb{R}^{N \times 3}$ and $F_c \in \mathbb{R}^{N \times C}$, we build a local neighborhood graph.
For each query point $p_i$ with feature $f_i$, we find its $k$-NN set $\mathcal{N}(i)$ in Euclidean space.
For each neighbor $p_j \in \mathcal{N}(i)$, we compute a relative positional encoding:
\begin{equation}
    e_{ij} = \Phi_{\text{pos}}(p_j - p_i),
\end{equation}
where $\Phi_{\text{pos}}$ is an MLP mapping 3D relative coordinates to an embedding.
We then compute geometry-aware attention by injecting $e_{ij}$ into both key and value paths:
\begin{align}
    \alpha_{ij} &= \text{Softmax}_{j \in \mathcal{N}(i)} \left( \frac{(W_q f_i) \cdot (W_k f_j + e_{ij})^T}{\sqrt{d}} \right), \\
    h_i &= \sum_{j \in \mathcal{N}(i)} \alpha_{ij} (W_v f_j + e_{ij}),
\end{align}
where $d$ is the head dimension.
The outputs are passed through a standard FFN with residual connections to obtain the refined anomaly-aware representation for each point.
This design yields $O(Nk)$ aggregation cost while explicitly preserving canonical-space local topology.

\subsection{Unified Anomaly Scoring}
Given refined features $\{h_i\}_{i=1}^N$, we predict point-wise anomaly scores using a shared MLP $\Phi_{\text{score}}$:
\begin{equation}
    s_{\text{pt}}(i) = \Phi_{\text{score}}(h_i) \in \mathbb{R}.
\end{equation}
For object-level scoring, we aggregate the $K_{\text{top}}$ highest point scores to avoid diluting localized defects, given as:
\begin{equation}
I_K \triangleq \operatorname{TopK}\!\left(\{s_{\text{pt}}(j)\}_{j=1}^{N}\right),
\qquad
S_{\text{obj}} = \frac{1}{K} \sum_{i \in I_K} s_{\text{pt}}(i),
\end{equation}
where $K$ here represents $K_{\text{top}}$.

\subsection{Self-Supervised Training Strategy}

\subsubsection{Synthetic anomaly generation}
We train the attention and scoring modules using structured pseudo-anomalies synthesized on normal point clouds.
Given a normal point cloud with normals $P=\{(p_i,n_i)\}_{i=1}^N$, we randomly choose a center point $p_c$ to define a local perturbation region and apply one of three defect operators.
The smooth deformation operator applies a Gaussian-shaped displacement along the normal direction, centered at $p_c$, where a sign $\delta\in\{-1,1\}$ selects a bulge or a dent.
The linear incision operator applies an inward displacement that decays with the distance to a line segment $\ell$ through $p_c$.
Normals inside the perturbed region are updated to follow the displaced surface.
The operator equations, the normal updates, and the sampling range of every parameter are given in Appendix~\ref{app:synth}.
We validate the synthesis by comparing local normal variation and a curvature proxy computed from neighborhood PCA between real and synthesized defect regions, and report this dataset-level check in the same appendix.

\subsubsection{Training loss objective}
Binary pseudo-labels $y_i \in \{0,1\}$ indicate synthetically perturbed anomaly points ($y_i=1$) and normal points ($y_i=0$).
We enforce separation between score distributions using a hinge-style margin loss:
\begin{equation}
\begin{aligned}
    \mathcal{L}_{\text{margin}} &= \frac{1}{|\mathcal{P}_{\text{norm}}|} \sum_{i \in \mathcal{P}_{\text{norm}}} \max(0, s_{\text{pt}}(i) + m_{\text{margin}}) \\
    &+ \frac{1}{|\mathcal{P}_{\text{anom}}|} \sum_{j \in \mathcal{P}_{\text{anom}}} \max(0, -s_{\text{pt}}(j) + m_{\text{margin}}),
\end{aligned}
\end{equation}
where $\mathcal{P}_{\text{norm}}$ and $\mathcal{P}_{\text{anom}}$ are the sets of normal and anomalous points, respectively.
The constant $m_{\text{margin}}$ is the margin applied to both hinge terms.
This objective explicitly pushes the two score distributions apart, supporting robust defect localization at inference time.

\paragraph{Multi-prototype feature regularization.}
The score-level margin objective does not explicitly organize the underlying feature space.
Moreover, normal point features are inherently multi-modal in unified anomaly detection because object categories and local geometries vary substantially.
Representing them with a single center may therefore suppress useful geometric structure.
We instead maintain a class-agnostic dictionary $\mathcal{U}=\{u_r\}_{r=1}^{M}$ of $M$ unit-norm normal feature prototypes.
These feature prototypes are distinct from the category-specific shape prototypes used during canonicalizer pretraining and require no category labels.

The normal feature set $\mathcal{F}_{N}$ comprises features of all points from clean normal samples and unchanged points from synthetic samples, whereas $\mathcal{F}_{A}$ comprises features of synthetic anomaly points.
We define the similarity between a feature and its closest normal mode as:
\begin{equation}
    s_N(f;\mathcal{U}) = \max_{1 \leq r \leq M} f^{\top} u_r.
\end{equation}
The regularizer pulls each normal feature toward its closest prototype while forcing each synthetic anomaly feature away from even its most similar normal mode:
\begin{equation}
\begin{aligned}
    \mathcal{L}_{\text{pull}} &=
    \frac{1}{|\mathcal{F}_{N}|}
    \sum_{f \in \mathcal{F}_{N}}
    \left[1-s_N(f;\mathcal{U})\right], \\
    \mathcal{L}_{\text{push}} &=
    \frac{1}{|\mathcal{F}_{A}|}
    \sum_{f \in \mathcal{F}_{A}}
    \left[s_N(f;\mathcal{U})-\gamma_a\right]_{+}, \\
    \mathcal{L}_{\text{mp}} &=
    \mathcal{L}_{\text{pull}}+
    \lambda_{\text{push}}\mathcal{L}_{\text{push}}.
\end{aligned}
\end{equation}
Here, $[x]_{+}=\max(0,x)$ and $\gamma_a$ is the maximum allowed similarity to a normal prototype for an anomalous feature.
Each normal feature is assigned to $a(f)=\arg\max_r f^\top u_r$.
For the non-empty assignment set $\mathcal{A}_r=\{f\in\mathcal{F}_{N}\mid a(f)=r\}$, we update the corresponding prototype without gradients:
\begin{equation}
    u_r \leftarrow \operatorname{Norm}\left(
    \mu u_r + (1-\mu)\frac{1}{|\mathcal{A}_r|}
    \sum_{f\in\mathcal{A}_r}f\right),
\end{equation}
where $\mu$ is the exponential-moving-average momentum and $\operatorname{Norm}(\cdot)$ denotes $\ell_2$ normalization.
The complete detection objective is
\begin{equation}
    \mathcal{L}_{\text{det}} =
    \mathcal{L}_{\text{margin}} +
    \lambda_{\text{mp}}\mathcal{L}_{\text{mp}}.
\end{equation}
The dictionary is used only during training and discarded at inference, adding no inference-time computation.

\section{Experiments}
\label{sec:experiments}

\subsection{Datasets and Metrics}
\paragraph{Datasets.} We evaluate CRU3D-AD on Real3D-AD~\citep{liu2023real3d} and Anomaly-ShapeNet~\citep{li2024towards}.
Real3D-AD contains 12 categories of real industrial components with authentic defects, acquired as partial single-view scans.
Each category provides only four normal training samples and 100 test samples.
Anomaly-ShapeNet is a synthetic benchmark of 1,600 point clouds across 40 categories.
Following the unified protocol~\citep{cheng2025mc3d}, we train one model on the pooled normal samples of all categories and evaluate it on the combined test set.

\paragraph{Metrics.}

Following the conventional protocol~\citep{bergmann2023anomaly}, we report AUROC at two granularities: object-level AUROC (O-AUROC) for detection, i.e., how well the model separates anomalous point clouds from normal ones, and point-level AUROC (P-AUROC) for localization, computed by comparing per-point anomaly scores with the corresponding ground-truth labels. Both are macro-averaged over categories so that larger categories do not dominate.

\subsection{Experimental Settings}

\paragraph{Baseline methods.}
To comprehensively evaluate the performance of our proposed CRU3D-AD, we compare it against various anomaly detection methods.
The main text focuses on quantitative comparisons with recent and highly competitive baselines, specifically Reg3D-AD~\citep{liu2023real3d}, Group3AD~\citep{zhu2024towards}, ISMP~\citep{liang2025look}, Reg2Inv~\citep{yu2025registration}, PASDF~\citep{zheng2025bridging}, \revised{PO3AD~\citep{ye2025po3ad},} MC3D-AD~\citep{cheng2025mc3d}, and SeDiR~\citep{kim2026semantically}.
The complete evaluation results, which also include earlier approaches such as BTF~\citep{horwitz2023back}, M3DM~\citep{wang2023multimodal}, PatchCore~\citep{roth2022towards}, CPMF~\citep{cao2024complementary}, are detailed in the supplementary material.

\paragraph{Implementation details.}

For each benchmark, we trained the canonicalizer from scratch using only its normal training split and kept it frozen during subsequent training.
Both benchmarks use 4,096-point inputs obtained by Farthest Point Sampling (FPS).
The DGCNN feature extractor, geometry-aware local attention module, and point-wise scorer were jointly trained for 400 epochs using Adam with a learning rate of $10^{-4}$ and cosine annealing.
Remaining training details and the hardware setup are provided in the supplementary material.

\paragraph{Inference protocol.}
Unless stated otherwise, each test sample was evaluated with a single forward pass on a deterministic FPS subsample of the same size used during training.
We additionally report a test-time augmentation (TTA) variant that averages predictions over $T=8$ independent random subsamples of the same object.
For each subsample, the object score is the mean of the $K_{\text{top}}$ highest point scores, and the reported object score is the average over the $T$ subsamples.
Point scores are propagated from each subsample to the full-resolution cloud by nearest-neighbor assignment and then averaged before computing point-level AUROC.
The network weights, the neighborhood size $k$, and $K_{\text{top}}$ are identical to the single-pass setting, and no retraining is involved.
Rows marked ``w/ TTA'' in Table~\ref{tab:compare_avg} follow this protocol at a cost of $T$ forward passes per sample.

\begin{table*}[t]
\centering
\caption{Average object-level (O) and point-level (P) AUROC results (\%) on Real3D-AD and Anomaly-ShapeNet. Methods marked with * indicate that they were trained and evaluated in a unified setting. \textbf{Bold} values indicate the best performance in the unified setting.}
\resizebox{0.9\linewidth}{!}{
\begin{tabular}{c l cc cc}
\toprule
& & \multicolumn{2}{c}{Real3D-AD} & \multicolumn{2}{c}{Anomaly-ShapeNet} \\
\cmidrule(lr){3-4}\cmidrule(lr){5-6}
Type & Method & O-AUROC & P-AUROC & O-AUROC & P-AUROC \\
\midrule
\multirow{5}{*}{Single}
& Reg3D-AD~\cite{liu2023real3d} & 70.4 & 70.5 & 57.2 & 66.8 \\
& Group3AD~\cite{zhu2024towards} & 75.1 & 73.5 & -- & -- \\
& ISMP~\cite{liang2025look} & 75.7 & 83.6 & -- & -- \\
& Reg2Inv~\cite{yu2025registration} & 78.0 & 87.8 & 86.1 & 88.2 \\
& PASDF~\cite{zheng2025bridging} & 80.2 & 74.5 & 90.0 & 89.7 \\
\midrule
\multirow{8}{*}{Unified}
& ISMP*~\cite{liang2025look} & 48.4 & 46.7 & -- & -- \\
& Reg2Inv*~\cite{yu2025registration} & 57.1 & 61.8 & 54.2 & 69.8 \\
& PASDF*~\cite{zheng2025bridging} & 51.2 & 49.5 & 54.0 & 51.5 \\
& \revised{PO3AD*~\cite{ye2025po3ad}} & \revised{65.1} & \revised{70.5} & \revised{77.5} & \revised{88.0} \\
& MC3D-AD~\cite{cheng2025mc3d} & 78.2 & 76.8 & 84.2 & 74.8 \\
& SeDiR~\cite{kim2026semantically}   & \textbf{81.0} & 80.6 & \textbf{93.3} & 81.0 \\
& CRU3D-AD (Ours) & 75.5 & 85.5 & 87.0 & 92.1 \\
& CRU3D-AD w/ TTA (Ours) & 78.9 & \textbf{87.0} & 89.2 & \textbf{93.9} \\
\bottomrule
\end{tabular}
}
\vspace{-1.0em}
\label{tab:compare_avg}
\end{table*}

\subsection{Main Evaluation Results}
Table~\ref{tab:compare_avg} compares CRU3D-AD with recent baselines under the unified
setting on both benchmarks.
CRU3D-AD gives the strongest point-level localization on
Real3D-AD and Anomaly-ShapeNet, while its object-level detection stays within the range
of the unified baselines.
Notably, our empirical evaluations reveal that prior rotation-invariant and alignment-based paradigms, namely Reg2Inv~\citep{yu2025registration} and PASDF~\citep{zheng2025bridging}, suffer severe performance degradation in the unified setting. 
Reg2Inv relies on a memory bank of normal features, where mixing diverse categories leads to frequent cross-category retrievals (Figure~\ref{fig:reg2inv_cross}).
For PASDF, the limitation is two-fold. First, modeling highly diverse geometric topologies within a single shared Signed Distance Field (SDF) overwhelms the network capacity, resulting in over-smoothed shape reconstructions.
Second, the pose alignment mechanism in PASDF strictly requires pairing the input point cloud with a category-matched template to function correctly. Since the category of an incoming test sample is unknown in the unified setting, evaluating PASDF inherently necessitates an oracle to manually provide the corresponding template. Relying on such oracle template pairing fundamentally violates the strict class-agnostic assumption of the unified setting.

\paragraph{Comparisons on Real3D-AD.}

Table~\ref{tab:compare_avg} shows that CRU3D-AD attains the highest point-level accuracy among unified methods on Real3D-AD, reaching 85.5\% P-AUROC and 87.0\% with test-time augmentation.
Under TTA, CRU3D-AD outperforms SeDiR~\citep{kim2026semantically} by 6.4\% and MC3D-AD~\citep{cheng2025mc3d} by 10.2\%.
Object-level detection is more constrained, at 75.5\% and 78.9\% under TTA, which is comparable to MC3D-AD but 2.1\% behind SeDiR.
Real3D-AD provides only four normal scans per category, and its single-view acquisition leaves sensor noise and incomplete surfaces that raise the scores of normal regions, so the object-level margin stays narrow even when the defect itself is localized correctly.
Qualitative results on Real3D-AD are shown in Figures~\ref{fig:visual_appendix} and~\ref{fig:visual_reg2inv} in the appendix.

\begin{table}[t]
\centering
\caption{Ablation study on both benchmarks (AUROC \%). \textit{Align} is canonical alignment, \textit{Local} is geometry-aware local attention, and \textit{Synthetic} is synthetic anomaly generation. $\circ$ marks a canonicalizer with random, untrained weights, which is still \mbox{SO(3)}-equivariant by construction.}
\label{tab:ablation}
\resizebox{0.7\linewidth}{!}{
\begin{tabular}{ccc|cc|cc}
\toprule
\multicolumn{3}{c|}{Components} & \multicolumn{2}{c|}{Real3D-AD} & \multicolumn{2}{c}{Anomaly-ShapeNet} \\
\cmidrule(r){1-3}\cmidrule(lr){4-5}\cmidrule(l){6-7}
\textit{Align} & \textit{Local} & \textit{Synthetic} & O-AUROC & P-AUROC & O-AUROC & P-AUROC \\
\midrule
           & \checkmark & \checkmark & 57.7 & 75.1 & 74.0 & 83.2 \\
$\circ$    & \checkmark & \checkmark & 70.0 & 85.4 & 79.1 & 86.6 \\
\checkmark &            & \checkmark & 44.5 & 81.1 & 68.3 & 91.0 \\
\checkmark & \checkmark &            & 49.0 & 51.1 & 51.4 & 46.7 \\
\checkmark & \checkmark & \checkmark & \textbf{75.5} & \textbf{85.5} & \textbf{87.0} & \textbf{92.1} \\
\bottomrule
\end{tabular}
}
\vspace{-0.5em}
\end{table}

\begin{figure}[t]
    \centering
    \includegraphics[width=\linewidth]{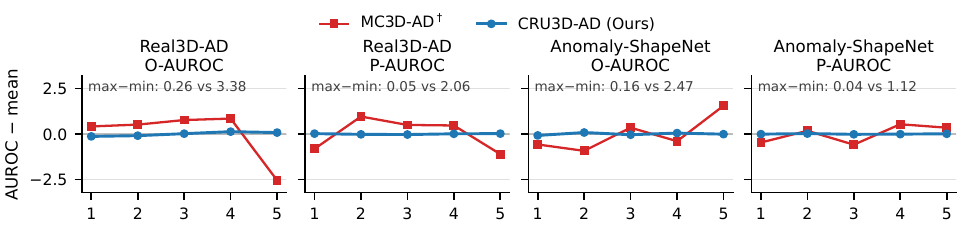}
    \caption{Stability under test-set reorientation. Each of the five runs applies one random \mbox{SO(3)} rotation to the whole test set, the same five rotations for both methods, without retraining. The vertical axis is the AUROC of a run minus that method's mean AUROC over the five runs, so each curve is centered on its own mean and the four panels share one scale. The number in each panel is the max$-$min spread of CRU3D-AD against MC3D-AD. $^\dagger$MC3D-AD is our reproduction. Absolute values are listed in Table~\ref{tab:rotation_stability} in the appendix.}
    \label{fig:rotation_stability}
    \vspace{-1.5em}
\end{figure}

\paragraph{Comparisons on Anomaly-ShapeNet.}

\revised{CRU3D-AD also leads every unified method at point level on Anomaly-ShapeNet.}
As presented in Table~\ref{tab:compare_avg}, CRU3D-AD achieves 92.1\% P-AUROC and 87.0\% O-AUROC, which test-time augmentation raises to 93.9\% and 89.2\%.
Under TTA, CRU3D-AD outperforms SeDiR by 12.9\%, MC3D-AD by 19.1\%\revised{, and PO3AD$^{*}$ by 5.9\%} at point level.
Object-level detection exceeds MC3D-AD by 5.0\% in the same setting but remains 4.1\% behind SeDiR.

\revised{MC3D-AD and SeDiR} score reconstruction discrepancy on group tokens.
MC3D-AD pools the difference between reconstructed and input tokens, and SeDiR applies the same token-level construction over 1,024 groups.
CRU3D-AD instead predicts a score for every input point and trains it against synthetic defects with a margin objective.
Our method is above both baselines at point level but within their range at object level, which may reflect this difference in scoring.
Qualitative results on Anomaly-ShapeNet are shown in Figures~\ref{fig:visual_appendix} and~\ref{fig:visual_reg2inv} in the appendix.

\subsection{Robustness to Test-Set Rotation}
Both benchmarks deliver each test sample in the pose recorded in the dataset, so the results reported so far do not show what happens when an object arrives turned some other way.
We draw five random \mbox{SO(3)} rotations and re-evaluate the trained models, applying one rotation to the whole test set in each run.
Figure~\ref{fig:rotation_stability} shows the deviation of each run from the method's own mean, and the largest movement of CRU3D-AD is 0.26 points at object level on Real3D-AD, against 3.38 for MC3D-AD.
Each draw is a uniformly random rotation from the full rotation group rather than a small tilt, so the five runs span the range that a sweep from small to large angles would cover.
\revised{We also rotate every test object independently, using the same rotation for every method, and add the registration-based Reg2Inv and PASDF to the comparison in Table~\ref{tab:rot_persample}.
With their per-category models and the template of the test sample's own category, both are robust to rotation.
When the template comes from another category, their object-level AUROC falls to chance.
Registration thus depends on knowing the category of each test sample.
Reg2Inv also trains one model per category and takes up to 97.8~s per sample on Real3D-AD, whereas CRU3D-AD uses a single model and takes up to 526~ms, as Table~\ref{tab:efficiency_breakdown} reports.
Among methods that use no category information at test time, CRU3D-AD is the best on both benchmarks, with a standard deviation of at most 0.15 points across rotation seeds.}

\subsection{Ablation Study}

\begin{table*}[t]
\vspace{-2em}
\centering
\caption{\revised{Comparison under per-sample rotation (AUROC \%, mean $\pm$ std over five rotation seeds). Every method sees the same independent random \mbox{SO(3)} rotation for each test object. Reg2Inv and PASDF use per-category models with the template of the test sample's own or another category. For PASDF with the template of another category, registration retries are capped at three instead of the official ten. \textbf{Bold} marks the best method without category information at test time. $^\dagger$Our reproduction. $^*$Unified retraining.}}
\label{tab:rot_persample}
\resizebox{0.9\linewidth}{!}{
\begin{tabular}{l l cc cc}
\toprule
& & \multicolumn{2}{c}{Anomaly-ShapeNet} & \multicolumn{2}{c}{Real3D-AD} \\
\cmidrule(lr){3-4}\cmidrule(lr){5-6}
Setting & Method & O-AUROC & P-AUROC & O-AUROC & P-AUROC \\
\midrule
\multirow{2}{*}{\shortstack[l]{Per-category model,\\own-category template}}
& Reg2Inv & 87.7 $\pm$ 0.64 & 92.4 $\pm$ 0.18 & 82.0 $\pm$ 1.00 & 89.9 $\pm$ 0.29 \\
& PASDF   & 90.9 $\pm$ 1.27 & 89.6 $\pm$ 0.11 & 73.3 $\pm$ 0.41 & 73.3 $\pm$ 0.11 \\
\midrule
\multirow{2}{*}{\shortstack[l]{Per-category model,\\other-category template}}
& Reg2Inv & 50.8 $\pm$ 0.99 & 60.7 $\pm$ 0.65 & 54.4 $\pm$ 0.75 & 64.5 $\pm$ 0.63 \\
& PASDF   & 49.7 $\pm$ 0.84 & 48.9 $\pm$ 1.08 & 50.1 $\pm$ 0.48 & 48.1 $\pm$ 1.13 \\
\midrule
\multirow{3}{*}{\shortstack[l]{Unified model,\\no category information}}
& MC3D-AD$^\dagger$ & 82.6 $\pm$ 0.81 & 66.2 $\pm$ 0.34 & 73.7 $\pm$ 0.61 & 72.6 $\pm$ 0.18 \\
& PO3AD$^*$         & 77.3 $\pm$ 1.00 & 87.8 $\pm$ 0.30 & 60.6 $\pm$ 1.64 & 71.9 $\pm$ 0.65 \\
& CRU3D-AD (Ours)   & \textbf{86.8} $\pm$ 0.15 & \textbf{92.1} $\pm$ 0.02 & \textbf{75.4} $\pm$ 0.02 & \textbf{85.5} $\pm$ 0.01 \\
\bottomrule
\end{tabular}
}
\vspace{-1.2em}
\end{table*}

Table~\ref{tab:ablation} removes each CRU3D-AD module in turn on both benchmarks under the unified setting, and adds a control in which the canonicalizer keeps its random initial weights.
Removing \textit{Align} degrades O-AUROC by 13.0 points and P-AUROC by 8.9 points on Anomaly-ShapeNet, and by 17.8 and 10.4 points on Real3D-AD, since an instance-varying frame shifts the top-$K_{\text{top}}$ scores that the object score compares across samples.
A canonicalizer with random, untrained weights is still equivariant by construction and recovers part of this loss.
It stays 7.9 and 5.5 points below the trained canonicalizer at object level but within 5.5 and 0.1 points at point level, so the learned frame benefits object-level scoring more than localization.
\revised{Equivariance alone maps every rotated copy of a shape to the same frame, which already serves point-level scoring, whereas training with $\mathcal{L}_{\text{proto}}$ and $\mathcal{L}_{\text{pair}}$ places samples of a category in a shared frame and keeps this frame stable under defects, as illustrated in Figure~\ref{fig:canon_alignment}.

We measure both effects with the residual angle of the rotation that best overlaps two point clouds in their canonical frames (Appendix~\ref{app:frame}).
Compared with random weights, the trained canonicalizer lowers the residual angle between normal samples of the same category on the Anomaly-ShapeNet test set from 27.6$^\circ$ to 8.2$^\circ$.
Real3D-AD test scans, however, are single views that often show different sides of an object.
The rotation that best overlaps two such scans need not align their frames.
We therefore use the complete training shapes of both benchmarks, where the residual angle falls from 31.6$^\circ$ to 12.4$^\circ$ on Anomaly-ShapeNet and from 68.4$^\circ$ to 46.5$^\circ$ on Real3D-AD.
The trained canonicalizer also lowers the residual angle between a normal sample and its copy with one synthetic defect from 6.3$^\circ$ to 2.6$^\circ$ on Anomaly-ShapeNet and from 2.5$^\circ$ to 1.0$^\circ$ on Real3D-AD (Table~\ref{tab:frame_defect}).}
Global attention in place of \textit{Local} costs 18.7 and 31.0 O-AUROC points but only 1.1 and 4.4 P-AUROC points, because aggregating over every point flattens the score peaks that the object score averages while largely preserving their ordering.
Training without \textit{Synthetic} is the most damaging ablation: both metrics fall to chance on both benchmarks, since the margin objective then sees only normal points and nothing in the training signal separates a defect from an unusual but normal region.

\section{Conclusion}
\label{sec:conclusion}

We introduced CRU3D-AD, a unified 3D anomaly detection framework that maps unaligned point clouds into a shared canonical space and detects defects from the resulting geometry.
On Real3D-AD and Anomaly-ShapeNet, CRU3D-AD achieves the best point-level localization among unified methods while remaining competitive at the object level.
Learned canonicalization provides a practical route to scalable inspection without per-category retraining.
A shape with a nontrivial symmetry group admits no unique canonical frame, and neither of our losses resolves that ambiguity.
Object-level detection also trails the strongest unified baseline, by 2.1 and 4.1 points under test-time augmentation, while point-level localization leads on both benchmarks.
The gap follows false positives on locally unusual normal geometry, where sensor noise and incomplete surfaces raise point scores that the object score averages.
Suppressing these responses and resolving symmetry explicitly are one promising future work.
\revised{Some defect types that are not synthesized in training are also localized less accurately than the synthesized ones.
One way to address this is to reconstruct the normal shape in the canonical frame and score deviations from it, without relying on synthesized defects.}

\subsection*{AI use statement}

In this work, we used generative AI tools for proofreading and for editing the
writing of this paper. We have not used generative AI tools for research
ideation, for the design of the method, or for the design of the experiments,
and the remaining disclosure categories are not applicable to this work. We have
reviewed all AI-assisted work. Every suggested edit was checked against our
intended meaning and was accepted or rewritten by the authors, and the technical
content of each sentence is our own. We take responsibility for the final
content of this work, including text, claims or artifacts produced with the aid
of generative AI.

\subsection*{Ethics statement}

This work studies anomaly detection on two public point-cloud benchmarks,
Real3D-AD~\citep{liu2023real3d} and Anomaly-ShapeNet~\citep{li2024towards}. Both
consist of scans and synthetic models of manufactured objects and contain no
human subjects, no personally identifiable information, and no sensitive
content. We used them under their released terms and did not collect any new
data. The intended application is industrial quality inspection. As with any
inspection system, a missed defect can carry a safety cost, so the point-level
scores our method produces are meant to support human inspection rather than
replace it, and the limitations we report in Section~\ref{sec:conclusion} bear
on where that support is weaker. We declare no conflicts of interest.

\subsection*{Reproducibility statement}

Both benchmarks are public, and the preprocessing we apply to them, including
the voxel downsampling of Real3D-AD and the normal re-estimation that follows
canonicalization and each synthetic defect, is described in
Appendix~\ref{app:train}. That subsection also lists every optimizer setting,
loss weight, and architectural hyperparameter for both stages, and
Appendix~\ref{app:synth} gives the defect operator equations together with the
sampling range of each of their parameters. The hardware and software used for
all runs, including the efficiency measurements, are stated in
Appendix~\ref{app:hw}. Appendix~\ref{app:baselines} describes how we adapted the
single-category baselines to the unified setting, since those numbers are not
taken from published tables. Table~\ref{tab:random_seed} reports the variation
across five random seeds. %

\section*{Acknowledgement}
This work was supported by the Institute of Information
\& Communications Technology Planning \& Evaluation (IITP)
grant funded by the Korea government (MSIT)
[RS-2021-II211341, Artificial Intelligence Graduate School
Program (Chung-Ang University), and RS-2022-II220124,
Development of Artificial Intelligence Technology for
Self-Improving Competency-Aware Learning Capabilities].

\bibliography{iclr2027_conference}

@String(CVPR  = {IEEE Conf. Comput. Vis. Pattern Recog.})

@String(CVPRW = {IEEE Conf. Comput. Vis. Pattern Recog. Worksh.})

@String(AAAI  = {AAAI})

@String(IJCAI = {IJCAI})

@String(TOG   = {ACM Trans. Graph.})

@String(CVPR  = {CVPR})

@String(CVPRW = {CVPRW})

@String(TOG   = {ACM TOG})

@article{kim2026ted,
  title={TED: Text-Axis Evidence Decomposition for Prompted Anomaly Localization},
  author={Kim, JinYoung and Kim, Geonho and Park, GiJeong and Lee, Geonu and Yoo, YoungJoon},
  journal={arXiv preprint arXiv:2609.39033},
  year={2026}
}

@article{tae2026revealing,
  title={Revealing Corruption-Induced Pairwise Ranking Changes in CLIP-Based Anomaly Detection Beyond AUROC},
  author={Tae, Hayoung and Yoo, Youngjoon},
  journal={IEEE Access},
  year={2026},
  publisher={IEEE}
}

@article{na2025fastadnet,
  title={FastADnet: Fast anomaly detection via core-feature centered cluster reconstruction network},
  author={Na, Daeyeob and Yoo, Youngjoon},
  journal={IEEE Access},
  volume={13},
  pages={30350--30364},
  year={2025},
  publisher={IEEE}
}

@inproceedings{wang2023multimodal,
  title={Multimodal industrial anomaly detection via hybrid fusion},
  author={Wang, Yue and Peng, Jinlong and Zhang, Jiangning and Yi, Ran and Wang, Yabiao and Wang, Chengjie},
  booktitle={Proceedings of the IEEE/CVF conference on computer vision and pattern recognition},
  pages={8032--8041},
  year={2023}
}

@inproceedings{horwitz2023back,
  title={Back to the feature: classical 3d features are (almost) all you need for 3d anomaly detection},
  author={Horwitz, Eliahu and Hoshen, Yedid},
  booktitle={2023 IEEE/CVF Conference on Computer Vision and Pattern Recognition Workshops (CVPRW)},
  pages={2968--2977},
  year={2023},
  organization={IEEE}
}

@inproceedings{roth2022towards,
  title={Towards total recall in industrial anomaly detection},
  author={Roth, K. and Pemula, L. and Zepeda, J. and Sch{\"o}lkopf, B. and Brox, T. and Gehler, P.},
  booktitle={Proceedings of the IEEE/CVF Conference on Computer Vision and Pattern Recognition},
  pages={14318--14328},
  year={2022}
}

@inproceedings{liu2023simplenet,
  title={Simplenet: A simple network for image anomaly detection and localization},
  author={Liu, Z. and Zhou, Y. and Xu, Y. and Wang, Z.},
  booktitle={Proceedings of the IEEE/CVF Conference on Computer Vision and Pattern Recognition},
  pages={20402--20411},
  year={2023}
}

@inproceedings{you2022unified,
  title={A unified model for multi-class anomaly detection},
  author={You, Z. and Cui, L. and Shen, Y. and Yang, K. and Lu, X. and Zheng, Y. and Le, X.},
  booktitle={Advances in Neural Information Processing Systems},
  volume={35},
  pages={4571--4584},
  year={2022}
}

@inproceedings{zhou2024anomalyclip,
  title={Anomalyclip: Object-agnostic prompt learning for zero-shot anomaly detection},
  author={Zhou, Qihang and Pang, Guansong and Tian, Yu and He, Shibo and Chen, Jiming},
  booktitle={International Conference on Learning Representations},
  volume={2024},
  pages={49705--49737},
  year={2024}
}

@article{liu2023real3d,
  title={Real3d-ad: A dataset of point cloud anomaly detection},
  author={Liu, Jiaqi and Xie, Guoyang and Chen, Ruitao and Li, Xinpeng and Wang, Jinbao and Liu, Yong and Wang, Chengjie and Zheng, Feng},
  journal={Advances in Neural Information Processing Systems},
  volume={36},
  pages={30402--30415},
  year={2023}
}

@inproceedings{li2024towards,
  title={Towards scalable 3d anomaly detection and localization: A benchmark via 3d anomaly synthesis and a self-supervised learning network},
  author={Li, Wenqiao and Xu, Xiaohao and Gu, Yao and Zheng, Bozhong and Gao, Shenghua and Wu, Yingna},
  booktitle={Proceedings of the IEEE/CVF conference on computer vision and pattern recognition},
  pages={22207--22216},
  year={2024}
}

@inproceedings{yu2025registration,
  title     = {Registration is a Powerful Rotation-Invariance Learner for 3D Anomaly Detection},
  author    = {Yu, Yuyang and Chen, Zhengwei and Xu, Xuemiao and Zhang, Lei and Yang, Haoxin and Nie, Yongwei and He, Shengfeng},
  booktitle = {Advances in Neural Information Processing Systems},
  year      = {2025},
}

@inproceedings{cheng2025mc3d,
  title     = {MC3D-AD: A Unified Geometry-aware Reconstruction Model for Multi-category 3D Anomaly Detection},
  author    = {Cheng, Jiayi and Gao, Can and Zhou, Jie and Wen, Jiajun and Dai, Tao and Wang, Jinbao},
  booktitle = {Proceedings of the International Joint Conference on Artificial Intelligence},
  year={2025}
}

@inproceedings{zheng2025bridging,
  title={Bridging 3d anomaly localization and repair via high-quality continuous geometric representation},
  author={Zheng, Bozhong and Gan, Jinye and Xu, Xiaohao and Chen, Xintao and Li, Wenqiao and Huang, Xiaonan and Ni, Na and Wu, Yingna},
  booktitle={Proceedings of the IEEE/CVF International Conference on Computer Vision},
  pages={27063--27072},
  year={2025}
}

@article{cao2024complementary,
  title={Complementary pseudo multimodal feature for point cloud anomaly detection},
  author={Cao, Yunkang and Xu, Xiaohao and Shen, Weiming},
  journal={Pattern Recognition},
  volume={156},
  pages={110761},
  year={2024},
  publisher={Elsevier}
}

@inproceedings{zhao2021point,
  title={Point transformer},
  author={Zhao, Hengshuang and Jiang, Li and Jia, Jiaya and Torr, Philip HS and Koltun, Vladlen},
  booktitle={Proceedings of the IEEE/CVF international conference on computer vision},
  pages={16259--16268},
  year={2021}
}

@article{vaswani2017attention,
  title={Attention is all you need},
  author={Vaswani, Ashish and Shazeer, Noam and Parmar, Niki and Uszkoreit, Jakob and Jones, Llion and Gomez, Aidan N and Kaiser, {\L}ukasz and Polosukhin, Illia},
  journal={Advances in neural information processing systems},
  volume={30},
  year={2017}
}

@article{guo2021pct,
  title={Pct: Point cloud transformer},
  author={Guo, Meng-Hao and Cai, Jun-Xiong and Liu, Zheng-Ning and Mu, Tai-Jiang and Martin, Ralph R and Hu, Shi-Min},
  journal={Computational visual media},
  volume={7},
  number={2},
  pages={187--199},
  year={2021},
  publisher={Springer}
}

@inproceedings{bergmann2023anomaly,
  title={Anomaly detection in 3d point clouds using deep geometric descriptors},
  author={Bergmann, Paul and Sattlegger, David},
  booktitle={Proceedings of the IEEE/CVF Winter Conference on Applications of Computer Vision},
  pages={2613--2623},
  year={2023}
}

@inproceedings{zhu2024towards,
  title={Towards high-resolution 3d anomaly detection via group-level feature contrastive learning},
  author={Zhu, Hongze and Xie, Guoyang and Hou, Chengbin and Dai, Tao and Gao, Can and Wang, Jinbao and Shen, Linlin},
  booktitle={Proceedings of the 32nd ACM International Conference on Multimedia},
  pages={4680--4689},
  year={2024}
}

@inproceedings{liang2025look,
  title={Look inside for more: Internal spatial modality perception for 3d anomaly detection},
  author={Liang, Hanzhe and Xie, Guoyang and Hou, Chengbin and Wang, Bingshu and Gao, Can and Wang, Jinbao},
  booktitle={Proceedings of the AAAI Conference on Artificial Intelligence},
  volume={39},
  pages={5146--5154},
  year={2025}
}

@inproceedings{bolles1981ransac,
  title={A ransac-based approach to model fitting and its application to finding cylinders in range data.},
  author={Bolles, Robert C and Fischler, Martin A},
  booktitle={Ijcai},
  volume={1981},
  pages={637--643},
  year={1981}
}

@inproceedings{besl1992method,
  title={Method for registration of 3-D shapes},
  author={Besl, Paul J and McKay, Neil D},
  booktitle={Sensor fusion IV: control paradigms and data structures},
  volume={1611},
  pages={586--606},
  year={1992},
  organization={Spie}
}

@inproceedings{defard2021padim,
  title={Padim: a patch distribution modeling framework for anomaly detection and localization},
  author={Defard, Thomas and Setkov, Aleksandr and Loesch, Angelique and Audigier, Romaric},
  booktitle={International conference on pattern recognition},
  pages={475--489},
  year={2021},
  organization={Springer}
}

@inproceedings{zavrtanik2021draem,
  title={Draem-a discriminatively trained reconstruction embedding for surface anomaly detection},
  author={Zavrtanik, Vitjan and Kristan, Matej and Sko{\v{c}}aj, Danijel},
  booktitle={Proceedings of the IEEE/CVF international conference on computer vision},
  pages={8330--8339},
  year={2021}
}

@inproceedings{jeong2023winclip,
  title={Winclip: Zero-/few-shot anomaly classification and segmentation},
  author={Jeong, Jongheon and Zou, Yang and Kim, Taewan and Zhang, Dongqing and Ravichandran, Avinash and Dabeer, Onkar},
  booktitle={Proceedings of the IEEE/CVF conference on computer vision and pattern recognition},
  pages={19606--19616},
  year={2023}
}

@inproceedings{cao2024adaclip,
  title={Adaclip: Adapting clip with hybrid learnable prompts for zero-shot anomaly detection},
  author={Cao, Yunkang and Zhang, Jiangning and Frittoli, Luca and Cheng, Yuqi and Shen, Weiming and Boracchi, Giacomo},
  booktitle={European conference on computer vision},
  pages={55--72},
  year={2024},
  organization={Springer}
}

@inproceedings{huang2024adapting,
  title={Adapting visual-language models for generalizable anomaly detection in medical images},
  author={Huang, C. and Jiang, A. and Feng, J. and Zhang, Y. and Wang, X. and Wang, Y.},
  booktitle={Proceedings of the IEEE/CVF Conference on Computer Vision and Pattern Recognition},
  pages={11375--11385},
  year={2024}
}

@article{zavrtanik2021reconstruction,
  title={Reconstruction by inpainting for visual anomaly detection},
  author={Zavrtanik, Vitjan and Kristan, Matej and Sko{\v{c}}aj, Danijel},
  journal={Pattern Recognition},
  volume={112},
  pages={107706},
  year={2021},
  publisher={Elsevier}
}

@article{pang2023masked,
  title={Masked autoencoders for 3d point cloud self-supervised learning},
  author={Pang, Yatian and Tay, Eng Hock Francis and Yuan, Li and Chen, Zhenghua},
  journal={World Scientific Annual Review of Artificial Intelligence},
  volume={1},
  pages={2440001},
  year={2023},
  publisher={World Scientific}
}

@inproceedings{dosovitskiy2021image,
  title={An image is worth 16x16 words: Transformers for image recognition at scale},
  author={Dosovitskiy, Alexey and Beyer, Lucas and Kolesnikov, Alexander and Weissenborn, Dirk and Zhai, Xiaohua and Unterthiner, Thomas and Dehghani, Mostafa and Minderer, Matthias and Heigold, Georg and Gelly, Sylvain and others},
  booktitle={International Conference on Learning Representations},
  year={2021},
}

@inproceedings{caron2021emerging,
  title={Emerging properties in self-supervised vision transformers},
  author={Caron, Mathilde and Touvron, Hugo and Misra, Ishan and J{\'e}gou, Herv{\'e} and Mairal, Julien and Bojanowski, Piotr and Joulin, Armand},
  booktitle={Proceedings of the IEEE/CVF international conference on computer vision},
  pages={9650--9660},
  year={2021}
}

@inproceedings{park2019deepsdf,
  title={Deepsdf: Learning continuous signed distance functions for shape representation},
  author={Park, Jeong Joon and Florence, Peter and Straub, Julian and Newcombe, Richard and Lovegrove, Steven},
  booktitle={Proceedings of the IEEE/CVF conference on computer vision and pattern recognition},
  pages={165--174},
  year={2019}
}

@inproceedings{zhou2019continuity,
  title={On the continuity of rotation representations in neural networks},
  author={Zhou, Yi and Barnes, Connelly and Lu, Jingwan and Yang, Jimei and Li, Hao},
  booktitle={Proceedings of the IEEE/CVF conference on computer vision and pattern recognition},
  pages={5745--5753},
  year={2019}
}

@inproceedings{deng2021vector,
  title={Vector Neurons: A General Framework for {SO(3)}-Equivariant Networks},
  author={Deng, Congyue and Litany, Or and Duan, Yueqi and Poulenard, Adrien and Tagliasacchi, Andrea and Guibas, Leonidas J},
  booktitle={Proceedings of the IEEE/CVF International Conference on Computer Vision},
  pages={12200--12209},
  year={2021}
}

@inproceedings{kaba2023equivariance,
  title={Equivariance with Learned Canonicalization Functions},
  author={Kaba, S{\'e}kou-Oumar and Mondal, Arnab Kumar and Zhang, Yan and Bengio, Yoshua and Ravanbakhsh, Siamak},
  booktitle={International Conference on Machine Learning},
  pages={15546--15566},
  year={2023},
  organization={PMLR}
}

@article{wang2019dynamic,
  title={Dynamic graph cnn for learning on point clouds},
  author={Wang, Yue and Sun, Yongbin and Liu, Ziwei and Sarma, Sanjay E and Bronstein, Michael M and Solomon, Justin M},
  journal={ACM Transactions on Graphics (tog)},
  volume={38},
  number={5},
  pages={1--12},
  year={2019},
  publisher={Acm New York, NY, USA}
}

@inproceedings{kim2026semantically,
  title={A Semantically Disentangled Unified Model for Multi-category 3D Anomaly Detection},
  author={Kim, SuYeon and Lee, Wongyu and Cho, MyeongAh},
  booktitle={Proceedings of the IEEE/CVF Conference on Computer Vision and Pattern Recognition},
  pages={33036--33045},
  year={2026}
}

@inproceedings{fan2017point,
  title={A point set generation network for 3d object reconstruction from a single image},
  author={Fan, Haoqiang and Su, Hao and Guibas, Leonidas J},
  booktitle={Proceedings of the IEEE conference on computer vision and pattern recognition},
  pages={605--613},
  year={2017}
}

@inproceedings{ye2025po3ad,
  title={Po3ad: Predicting point offsets toward better 3d point cloud anomaly detection},
  author={Ye, Jianan and Zhao, Weiguang and Yang, Xi and Cheng, Guangliang and Huang, Kaizhu},
  booktitle={2025 IEEE/CVF Conference on Computer Vision and Pattern Recognition (CVPR)},
  pages={1353--1362},
  year={2025},
  organization={IEEE}
}

@inproceedings{kang2026hierarchical,
    author    = {Kang, Xueyang and Li, Zizhao and Lan, Tian and Gong, Dong and Khoshelham, Kourosh and Nan, Liangliang},
    title     = {Hierarchical Point-Patch Fusion with Adaptive Patch Codebook for 3D Shape Anomaly Detection},
    booktitle = {Proceedings of the IEEE/CVF Conference on Computer Vision and Pattern Recognition (CVPR)},
    month     = {June},
    year      = {2026},
    pages     = {24258-24267}
}

@inproceedings{sajnani2022condor,
  title={Condor: Self-supervised canonicalization of 3d pose for partial shapes},
  author={Sajnani, Rahul and Poulenard, Adrien and Jain, Jivitesh and Dua, Radhika and Guibas, Leonidas J and Sridhar, Srinath},
  booktitle={2022 IEEE/CVF Conference on Computer Vision and Pattern Recognition (CVPR)},
  pages={16948--16958},
  year={2022},
  organization={IEEE}
}
\bibliographystyle{iclr2027_conference}

\appendix
\newpage
\setcounter{table}{0}
\renewcommand{\thetable}{\Alph{table}}
\setcounter{figure}{0}
\renewcommand{\thefigure}{\Alph{figure}}
\section*{Appendix}

\section{Additional Implementation Details}
\label{app:impl}

\subsection{Training Configuration.}
\label{app:train}
Real3D-AD is far denser than Anomaly-ShapeNet, so we voxel-downsample each point cloud to 30,000 points before applying FPS.
Normals are re-estimated from geometry with a radius of $0.1$ and at most 30 neighbors, once after canonicalization and again after each synthetic defect is applied.
\revised{We trained the canonicalizer for 200 epochs on both benchmarks, with a batch size of eight on Anomaly-ShapeNet and six on Real3D-AD.}
We used AdamW with an initial learning rate of $10^{-3}$ and a weight decay of $10^{-2}$.
We set $\lambda_{\text{pair}}=\lambda_{\text{proto}}=1$, and each category queue stored eight canonical point clouds.
\revised{For each normal sample, the prototype $\bar{P}$ was drawn uniformly at random from the queue of its category.
After every update, we appended the canonical output of each normal sample in the batch to the queue of its category, and a full queue dropped its oldest entry.
The queues were filled during the first ten epochs, which used $\mathcal{L}_{\text{pair}}$ alone, and $\mathcal{L}_{\text{proto}}$ was applied from the eleventh epoch.}
Because the prototype loss keeps one queue per category, the canonicalizer needs a category label for every training sample.
That category label is never used again downstream, and a test sample is canonicalized and scored without any category information.
The registration-based baselines instead need a category label at test time, since the template they align to has to come from the test sample's own category.
We trained the feature extractor, geometry-aware local attention module, and point-wise scorer with a batch size of six and 100 updates per epoch.
We set the local neighborhood size to $k=64$ with $K_{\text{top}}=100$ on Anomaly-ShapeNet and $k=32$ with $K_{\text{top}}=200$ on Real3D-AD, since the single-view scans of Real3D-AD favor a tighter neighborhood and a broader score pool.
The normal feature prototypes were initialized from the first training batch by farthest-first sampling under cosine distance and updated with momentum $\mu=0.9$.
We used $M=8$ normal feature prototypes with $\lambda_{\text{mp}}=0.25$, and set $\gamma_a=0$, $\lambda_{\text{push}}=1$, and $m_{\text{margin}}=0.5$ on both benchmarks.
For the multi-prototype loss, we sampled at most 512 point features per object from each of the following sets: the original normal point cloud, the synthetic anomaly region, and the normal region of the synthetic anomaly sample.

\subsubsection{Hardware and Software.}
\label{app:hw}
We ran all experiments on a single NVIDIA RTX A6000 48~GB with dual Intel Xeon Gold 6248R CPUs at 3.00~GHz, using PyTorch 2.1.2 with CUDA 12.1 on Ubuntu 22.04.
The efficiency measurements in Table~\ref{tab:efficiency_breakdown} were taken on the same machine.

\begin{table*}[t]
\centering
\caption{Per-category P-AUROC (\%) on Anomaly-ShapeNet in the unified setting. \textbf{Bold} values indicate the best performance.}
\resizebox{\linewidth}{!}{
\begin{tabular}{l|ccccccccccc}
\toprule
\multicolumn{12}{c}{P-AUROC($\uparrow$)} \\
\midrule
Method & ashtray0 & bag0 & bottle0 & bottle1 & bottle3 & bowl0 & bowl1 & bowl2 & bowl3 & bowl4 & bowl5 \\
\midrule
Reg2Inv* & 80.5 & 82.0 & 76.8 & 81.5 & 93.6 & 81.0 & 57.4 & 61.6 & 74.9 & 68.1 & 54.4 \\
PASDF* & 56.7 & 45.6 & 60.2 & 50.0 & 52.1 & 54.1 & 39.3 & 46.8 & 39.9 & 49.7 & 37.9 \\
\revised{PO3AD*} & \revised{82.2} & \revised{96.1} & \revised{93.4} & \revised{90.8} & \revised{91.4} & \revised{89.2} & \revised{90.3} & \revised{94.6} & \revised{89.3} & \revised{95.7} & \revised{88.3} \\
MC3D-AD & 80.7 & 85.7 & 90.2 & 86.7 & 90.2 & 77.5 & 56.2 & 59.7 & 77.9 & 67.0 & 56.2 \\
SeDiR & 76.4 & 89.8 & 91.1 & 89.8 & 94.5 & 86.6 & 70.0 & 79.5 & 86.9 & 80.6 & 64.6 \\
CRU3D-AD (Ours) & 83.1 & 93.2 & 99.2 & 98.3 & 95.5 & 96.2 & 89.4 & 96.9 & \textbf{97.5} & 97.6 & 86.3 \\
CRU3D-AD w/ TTA (Ours) & \textbf{85.2} & \textbf{96.4} & \textbf{99.7} & \textbf{98.8} & \textbf{97.0} & \textbf{98.1} & \textbf{92.1} & \textbf{98.7} & 97.4 & \textbf{98.0} & \textbf{89.3} \\
\midrule\midrule
Method & bucket0 & bucket1 & cap0 & cap3 & cap4 & cap5 & cup0 & cup1 & eraser0 & headset0 & headset1 \\
\midrule
Reg2Inv* & 54.7 & 77.0 & 75.6 & 80.7 & 75.7 & 76.7 & 71.8 & 64.7 & 84.1 & 41.1 & 62.4 \\
PASDF* & 46.3 & 46.5 & 46.9 & 58.9 & 40.6 & 56.7 & 61.6 & 44.3 & 61.2 & 57.5 & 57.1 \\
\revised{PO3AD*} & \revised{86.8} & \revised{90.5} & \revised{89.4} & \revised{94.1} & \revised{\textbf{95.4}} & \revised{94.0} & \revised{88.4} & \revised{82.0} & \revised{91.7} & \revised{83.6} & \revised{\textbf{83.9}} \\
MC3D-AD & 90.2 & 86.8 & 85.4 & 90.3 & 85.8 & 88.2 & 76.3 & 69.4 & 82.0 & 66.6 & 59.2 \\
SeDiR & 71.7 & 88.4 & 90.0 & \textbf{97.2} & 94.0 & 95.0 & 87.1 & 84.2 & 74.8 & 70.8 & 68.7 \\
CRU3D-AD (Ours) & 97.0 & \textbf{96.8} & 96.3 & 95.0 & 90.9 & 92.7 & 95.8 & 94.5 & 98.9 & 83.7 & 83.8 \\
CRU3D-AD w/ TTA (Ours) & \textbf{97.9} & 96.5 & \textbf{97.3} & 95.7 & 92.5 & \textbf{95.8} & \textbf{97.3} & \textbf{97.3} & \textbf{99.3} & \textbf{87.7} & 83.2 \\
\midrule\midrule
Method & helmet0 & helmet1 & helmet2 & helmet3 & jar0 & phone & shelf0 & tap0 & tap1 & vase0 & vase1 \\
\midrule
Reg2Inv* & 53.4 & 52.0 & 75.2 & 66.9 & 83.8 & 83.4 & 55.9 & 60.8 & 48.7 & 68.6 & 70.6 \\
PASDF* & 48.2 & 41.3 & 49.4 & 57.1 & 53.5 & 62.4 & 64.0 & 60.7 & 59.9 & 65.9 & 44.5 \\
\revised{PO3AD*} & \revised{86.8} & \revised{85.0} & \revised{91.9} & \revised{78.6} & \revised{90.2} & \revised{78.2} & \revised{67.8} & \revised{\textbf{79.9}} & \revised{71.6} & \revised{93.0} & \revised{81.9} \\
MC3D-AD & 74.9 & 59.1 & 81.8 & 58.5 & 84.7 & 89.1 & 62.5 & 50.2 & 58.4 & 89.7 & 60.8 \\
SeDiR & 81.0 & 59.6 & 88.5 & 70.1 & 91.1 & 89.1 & 67.9 & 59.7 & 63.0 & 84.6 & 72.2 \\
CRU3D-AD (Ours) & 90.6 & 83.9 & 91.2 & 95.9 & 98.5 & 99.0 & 92.9 & 74.2 & 77.1 & 94.3 & 87.6 \\
CRU3D-AD w/ TTA (Ours) & \textbf{90.8} & \textbf{89.9} & \textbf{93.1} & \textbf{96.9} & \textbf{99.1} & \textbf{99.5} & \textbf{94.0} & 75.2 & \textbf{79.4} & \textbf{96.8} & \textbf{91.5} \\
\midrule\midrule
Method & vase2 & vase3 & vase4 & vase5 & vase7 & vase8 & vase9 & \multicolumn{4}{|c}{Average} \\
\midrule
Reg2Inv* & 82.6 & 65.4 & 54.2 & 62.6 & 67.8 & 93.5 & 68.9 & \multicolumn{4}{|c}{69.8} \\
PASDF* & 56.4 & 52.9 & 41.2 & 40.1 & 56.6 & 52.6 & 42.9 & \multicolumn{4}{|c}{51.5} \\
\revised{PO3AD*} & \revised{91.6} & \revised{83.8} & \revised{86.4} & \revised{\textbf{88.2}} & \revised{\textbf{91.8}} & \revised{95.8} & \revised{94.5} & \multicolumn{4}{|c}{\revised{88.0}} \\
MC3D-AD & 78.1 & 80.0 & 77.2 & 58.8 & 57.6 & 87.4 & 76.2 & \multicolumn{4}{|c}{74.8} \\
SeDiR & 85.0 & 83.0 & 88.4 & 76.6 & 77.7 & 90.0 & 83.5 & \multicolumn{4}{|c}{81.0} \\
CRU3D-AD (Ours) & 97.9 & 94.7 & 84.6 & 85.1 & 86.8 & 98.5 & 92.4 & \multicolumn{4}{|c}{92.1} \\
CRU3D-AD w/ TTA (Ours) & \textbf{98.5} & \textbf{96.7} & \textbf{90.1} & 86.3 & 90.8 & \textbf{99.0} & \textbf{96.4} & \multicolumn{4}{|c}{\textbf{93.9}} \\
\bottomrule
\end{tabular}
}
\label{tab:asn_p_unified}
\end{table*}

\subsubsection{Synthetic Anomaly Configuration.}
\label{app:synth}
\noindent\textbf{Smooth Deformation Operator.}
We formalize smooth surface deformations by applying a Gaussian-shaped displacement along the normal direction, centered at $p_c$:
\begin{equation}
p'_i = p_i + \delta \, \eta \, \exp\!\left(-\frac{\|p_i-p_c\|_2^2}{2\sigma_s^2}\right) n_i,
\end{equation}
where $\delta\in\{-1,1\}$ selects bulge or dent, $\eta$ sets the peak displacement, and $\sigma_s$ controls the spatial extent.
Here $S(p_i)$ denotes the scalar displacement magnitude in the above equation.
To keep the perturbed geometry consistent, we update normals using a tangent-plane gradient step:
\begin{equation}
g_i = \left(\mathbf{I}-n_i n_i^\top\right)(p_i-p_c), \qquad
\nabla S(p_i) = -\frac{S(p_i)}{\sigma_s^2}\, g_i,
\end{equation}
followed by renormalization:
\begin{equation}
n'_i = \frac{n_i - \nabla S(p_i)}{\|n_i - \nabla S(p_i)\|_2}.
\end{equation}

\noindent\textbf{Linear Incision Operator.}
We create thin linear incisions by sampling a 3D line segment $\ell$ through $p_c$ and applying an inward normal displacement that decays with the point-to-line distance:
\begin{equation}
p'_i = p_i - \eta \, \exp\!\left(-\frac{d(p_i,\ell)^2}{2\sigma_l^2}\right) n_i,
\end{equation}
where $d(p_i,\ell)$ is the Euclidean distance from $p_i$ to the line segment, $\eta$ controls incision depth, and $\sigma_l$ controls width.
To emulate surface roughness, we perturb normals with $\epsilon_i \sim \mathcal{N}(0,\sigma_n^2\mathbf{I})$ and renormalize:
\begin{equation}
n'_i = \frac{n_i + \epsilon_i}{\|n_i + \epsilon_i\|_2}.
\end{equation}

The operator-specific hyperparameters are sampled from uniform distributions, denoted by $\mathcal{U}(a,b)$, as follows:

\noindent\textbf{Smooth Deformation Operator (Bulges and Dents).}
\begin{itemize}
    \item Deformation direction ($\delta$): Randomly chosen from $\{-1, 1\}$ with equal probability to create either a bulge or a dent.
    \item Peak displacement ($\eta$): Sampled from $\mathcal{U}(0.01, 0.06)$, taken at the centre of the region and decaying outwards with the Gaussian below.
    \item Spatial extent ($\sigma_s$): We first define a local region radius $\rho \sim \mathcal{U}(0.05, 0.17)$. The spatial extent of the Gaussian is then set to $\sigma_s = 0.4\rho$, resulting in an effective range of $\sigma_s \in [0.02, 0.068]$.
\end{itemize}

\begin{figure}[t]
    \centering
    \includegraphics[width=0.7\linewidth]{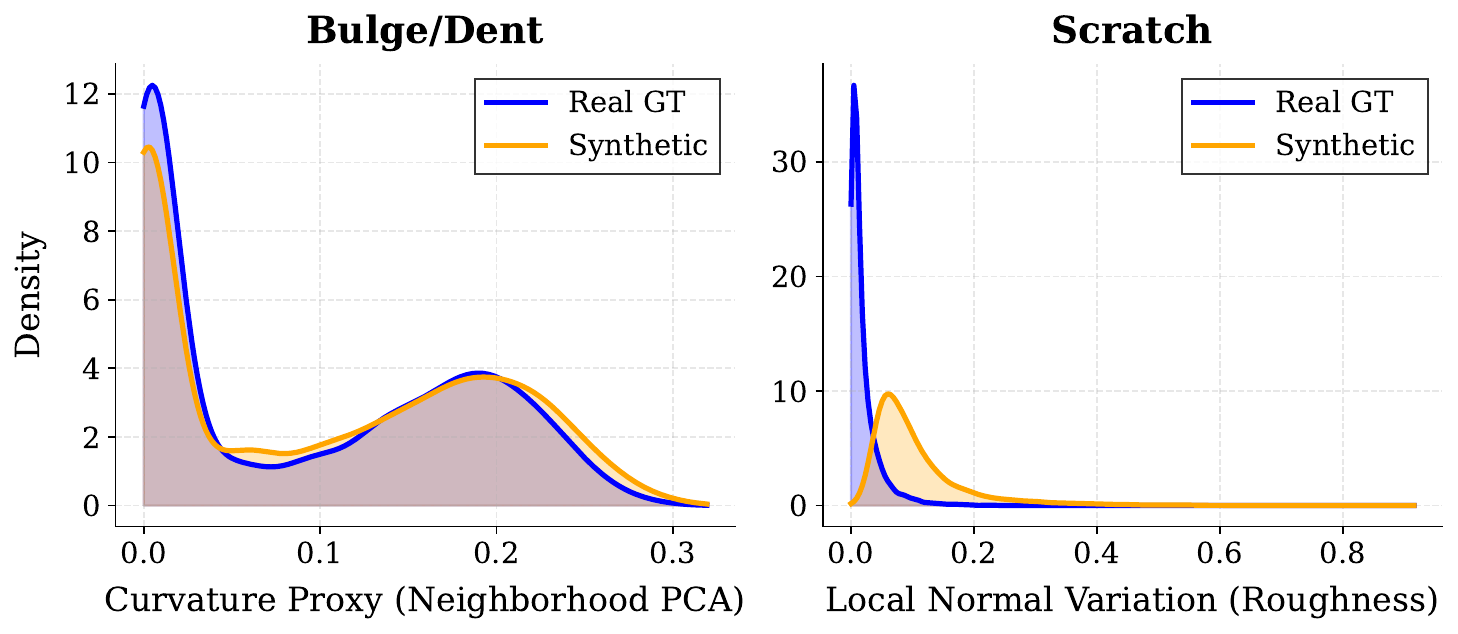}
    \caption{\textbf{Synthetic-to-real similarity of local geometry.}
    We compare distributions of local normal variation and a curvature proxy (neighborhood PCA) between real defect regions and synthesized defect regions, aggregated across categories.}
    \label{fig:synth_realism}
\end{figure}

\noindent\textbf{Linear Incision Operator (Scratches).}
\begin{itemize}
    \item Incision length ($L$): The length of the 3D line segment $\ell$ is sampled from $\mathcal{U}(0.05, 0.30)$, with a random 3D orientation.
    \item Incision depth ($\eta$): Sampled from $\mathcal{U}(0.01, 0.05)$. Note that scratches are strictly applied as inward displacements.
    \item Incision width ($\sigma_l$): We define a maximum thickness boundary $w_{\max}$ sampled from $\mathcal{U}(0.025, 0.050)$. The Gaussian decay width is set to $\sigma_l = w_{\max} / 2$, yielding $\sigma_l \in [0.0125, 0.025]$.
    \item Surface roughness ($\sigma_n$): The operator perturbs the normals inside the incision with a standard deviation of $\sigma_n = 0.2$. Because normals are re-estimated afterwards, only the displaced points carry the incision into training.
\end{itemize}

\noindent\textbf{Synthetic-to-Real Similarity of Local Geometry.}
We check how closely the operators above reproduce the local geometry of real defects.
For the smooth deformation operator we measure a curvature proxy computed from neighborhood PCA, and for the linear incision operator we measure local normal variation, since each descriptor captures the property that the corresponding operator manipulates.
Figure~\ref{fig:synth_realism} shows the two distributions aggregated across categories.
Bulges and dents follow the real distribution closely, including its bimodal shape.
Scratches span the same range but are shifted toward higher normal variation, so the synthesized incisions are rougher than real ones.

\subsubsection{Unified Adaptation of Single-Category Baselines.}
\label{app:baselines}
Rows marked with an asterisk report methods whose released implementations fit one model per category, so we adapted them to the unified setting ourselves.

\noindent\textbf{Reg2Inv.}
We retrained the feature extractor on the normal samples of all categories pooled into one training set and used the resulting single checkpoint for every category.
The memory bank is pooled in the same way.
We extracted features for every training sample of every category and normalized the position and shape components by their maxima over that pooled set.
The bank was then reduced to 10,000 entries with the approximate greedy coreset sampler at a rate of $0.1$.
Scoring uses five nearest neighbors, and scores are min-max normalized within each category.
We left the registration stage untouched, so a test sample is still aligned to a reference drawn from its own category.
Reg2Inv$^{*}$ therefore keeps the category information that its registration needs, and only the memory bank becomes category-agnostic.

\noindent\textbf{PASDF.}
Since the released method fits one signed distance field per category, the unified variant trains a single field over the pooled normal samples of all categories, for 2,000 epochs with a latent size of 64.
Its registration stage is unchanged and still runs FPFH, RANSAC and ICP against a template of the test sample's own category.
The reported numbers are therefore obtained with that template available.
What the unified setting removes from PASDF$^{*}$ is the per-category field, not the reference it registers to.

\noindent\textbf{ISMP.}
Two memory banks are used, one over learned point features and one over raw coordinates, and we pooled both across all categories.
Both banks are built and subsampled as above, and scoring uses three nearest neighbors.
Its registration is unchanged as well, so every test sample is aligned by FPFH and RANSAC to a template taken from the training set of its own category.

\noindent\textbf{\revised{PO3AD.}}
\revised{We retrained a single offset regressor on the normal samples of all categories pooled into one training set.
The network, losses, pseudo-anomaly synthesis, and rotation augmentation follow the released code.
Since the official 1,001 epochs would take more than eleven days per benchmark on one GPU, we trained for 100 epochs and shortened the cosine schedule to match.
The training loss changed by less than 0.001 over the last 20 epochs.
We evaluated the final checkpoint with the official evaluation code.
PO3AD has no registration stage, so PO3AD$^{*}$ uses no category information at test time.}

\section{Cross-Category Retrieval Analysis}
\label{app:cross_retrieval}

\begin{figure}[t]
    \centering
    \includegraphics[width=0.5\linewidth]{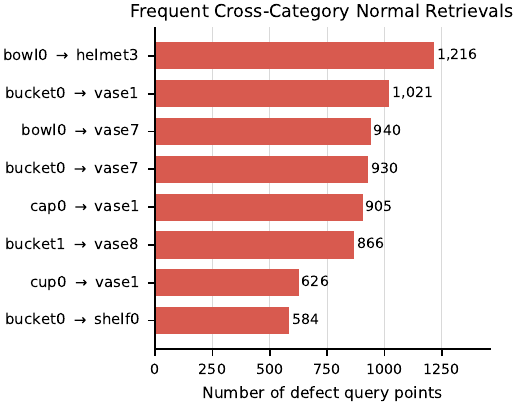}
    \caption{Cross-category retrievals of Reg2Inv$^{*}$ in the unified setting. Each bar counts the defect query points whose nearest normal feature in the pooled memory bank comes from the category on the right of the arrow.}
    \label{fig:reg2inv_cross}
\end{figure}

We examine which normal features the defect query points of Reg2Inv$^{*}$ retrieve from the pooled memory bank described above.
For every defect query point in the unified setting, we take its nearest normal feature in the bank and record the category that feature comes from.
Figure~\ref{fig:reg2inv_cross} lists the most frequent pairs in which the retrieved feature belongs to a different category than the query.
Rotation-invariant features do not keep the retrieval within the query's own category, and defect regions of bowl0, bucket0, and cap0 repeatedly match normal geometry of helmet3 and several vase categories.
Such a match returns a small distance, so the defect receives a low anomaly score even though the retrieved structure is unrelated to the query object.

\begin{table*}[t]
    \centering
    \caption{Stability of anomaly detection under test-set reorientation (AUROC \%). We apply five random \mbox{SO(3)} rotations, each to the whole test set, and re-evaluate without retraining. Within each dataset block the two methods are paired on each metric, and \textbf{bold} marks the smaller range in each pair. $^\dagger$MC3D-AD numbers are our own reproduction and therefore differ from the values quoted in the other tables.}
    \begin{tabular}{ll|cc}
        \toprule
        Dataset & Method & Mean $\pm$ Std & Max $-$ Min \\
        \midrule
        \multirow{4}{*}{Anomaly-ShapeNet}
          & MC3D-AD$^\dagger$ O-AUROC   &  83.16 $\pm$ 0.981  &  2.47  \\
          & CRU3D-AD O-AUROC            &  86.79 $\pm$ 0.065  &  \textbf{0.16}  \\
          & MC3D-AD$^\dagger$ P-AUROC   &  66.58 $\pm$ 0.499  &  1.12  \\
          & CRU3D-AD P-AUROC            &  92.10 $\pm$ 0.016  &  \textbf{0.04}  \\
        \midrule
        \multirow{4}{*}{Real3D-AD}
          & MC3D-AD$^\dagger$ O-AUROC   &  73.65 $\pm$ 1.429  &  3.38  \\
          & CRU3D-AD O-AUROC            &  75.35 $\pm$ 0.110  &  \textbf{0.26}  \\
          & MC3D-AD$^\dagger$ P-AUROC   &  73.20 $\pm$ 0.903  &  2.06  \\
          & CRU3D-AD P-AUROC            &  85.53 $\pm$ 0.023  &  \textbf{0.05}  \\
        \bottomrule
    \end{tabular}
    \label{tab:rotation_stability}
\end{table*}

\begin{table}[t]
    \centering
    \caption{Performance robustness across 5 random seeds (Mean $\pm$ Std). Evaluated under the unified setting.}
    \begin{tabular}{l|cc}
        \toprule
        Dataset & O-AUROC & P-AUROC \\
        \midrule
        Real3D-AD &  73.96 $\pm$ 1.26  &  86.58 $\pm$ 0.62  \\
        Anomaly-ShapeNet &  86.48 $\pm$ 0.51  &  92.50 $\pm$ 0.36  \\
        \bottomrule
    \end{tabular}
    \label{tab:random_seed}
\end{table}

\begin{table}[t]
    \centering
    \caption{Comparison of synthetic anomaly generation methods on Anomaly-ShapeNet (AUROC \%). Evaluated under the unified setting.}
    \begin{tabular}{l|cc}
        \toprule
        Method & O-AUROC & P-AUROC \\
        \midrule
        Gaussian Noise &  80.0  &  74.8  \\
        Structured (Ours) &  \textbf{87.0}  &  \textbf{92.1}  \\
        \bottomrule
    \end{tabular}
    \label{tab:synthetic_noise}
\end{table}

\begin{table}[t]
    \centering
    \caption{Effect of the local neighborhood size $k$ on both benchmarks. Evaluated under the unified setting. \textbf{Bold} values indicate the best performance in each column.}
    {\small
    \begin{tabular}{c|cc|cc}
        \toprule
        & \multicolumn{2}{c|}{Real3D-AD} & \multicolumn{2}{c}{Anomaly-ShapeNet} \\
        \cmidrule(lr){2-3}\cmidrule(lr){4-5}
        $k$ & O-AUROC & P-AUROC & O-AUROC & P-AUROC \\
        \midrule
        16 &  72.4  &  83.4  &  \textbf{87.0}  &  90.2  \\
        32 &  \textbf{75.5}  &  85.5  &  85.8  &  90.8  \\
        64 &  71.9  &  \textbf{86.7}  &  \textbf{87.0}  &  \textbf{92.1}  \\
        \bottomrule
    \end{tabular}
    }
    \label{tab:knn_ablation}
\end{table}

\section{Extended Evaluation Results}
We extend the comparison with four earlier point cloud anomaly detection baselines: BTF~\citep{horwitz2023back}, M3DM~\citep{wang2023multimodal}, PatchCore~\citep{roth2022towards}, and CPMF~\citep{cao2024complementary}.
Table~\ref{tab:real3d_auroc_full} details the full O-AUROC and P-AUROC scores across all individual categories for Real3D-AD.
For Anomaly-ShapeNet we report the two settings separately, since the 40 categories make a single combined table hard to read.
Tables~\ref{tab:asn_o_unified} and~\ref{tab:asn_p_unified} cover the unified setting, where every method is trained once on the pooled normal samples of all categories; this is the comparison our claims rest on.
Tables~\ref{tab:asn_o_single} and~\ref{tab:asn_p_single} list the single-category results, where each method is trained separately per category and therefore solves an easier problem.
The four added baselines stay below MC3D-AD and SeDiR on both benchmarks.
Among the unified methods, CRU3D-AD reaches the best point-level score on each.
With the eight-pass test-time augmentation it scores 93.9\% on Anomaly-ShapeNet and 87.0\% on Real3D-AD, against 81.0\% and 80.6\% for SeDiR.
A single pass lowers these to 92.1\% and 85.5\%, still ahead of SeDiR on both.
At object level it trails SeDiR, at 89.2\% and 78.9\% against 93.3\% and 81.0\%.

\section{More Ablation Studies}
In this section, we provide extended ablation studies to further validate the robustness and the architectural design choices of our proposed CRU3D-AD.

\noindent\textbf{Robustness to Random Seeds.}
We keep the canonicalizer fixed and retrain the detector in the unified setting with five random seeds.
Table~\ref{tab:random_seed} reports the resulting mean and standard deviation.
On both benchmarks the standard deviation stays below 1.3 at object level and below 0.7 at point level.
The detector therefore does not depend on a particular weight initialization.

\begin{table*}[t]
\centering
\caption{Ablation over all combinations of the three losses on both benchmarks (AUROC \%, mean $\pm$ standard deviation over three seeds). $\mathcal{L}_{\text{pair}}$ and $\mathcal{L}_{\text{proto}}$ train the canonicalizer, and $\mathcal{L}_{\text{mp}}$ trains the detector. When both canonicalizer losses are dropped, the canonicalizer keeps its random, untrained weights, marked $\circ$ as in Table~\ref{tab:ablation}. (a)~Each row keeps its canonicalizer and trains the detector with three seeds. The full model uses three of the five seeds of Table~\ref{tab:random_seed}, and Table~\ref{tab:ablation} reports one of these seeds for the full model and for the random-weight row. (b)~The canonicalizer is retrained with three seeds and the detector uses one seed. Bold marks the best mean in each column of a block.}
\label{tab:loss_ablation}
\resizebox{0.7\linewidth}{!}{
\begin{tabular}{ccc|cc|cc}
\toprule
\multicolumn{3}{c|}{Losses} & \multicolumn{2}{c|}{Real3D-AD} & \multicolumn{2}{c}{Anomaly-ShapeNet} \\
\cmidrule(r){1-3}\cmidrule(lr){4-5}\cmidrule(l){6-7}
$\mathcal{L}_{\text{pair}}$ & $\mathcal{L}_{\text{proto}}$ & $\mathcal{L}_{\text{mp}}$ & O-AUROC & P-AUROC & O-AUROC & P-AUROC \\
\midrule
\multicolumn{7}{l}{\textit{(a) Detector seeds}} \\
$\circ$    & $\circ$    &            & 71.6 $\pm$ 1.4 & 85.8 $\pm$ 0.3 & 77.2 $\pm$ 0.3 & 86.0 $\pm$ 0.7 \\
\checkmark &            &            & 72.8 $\pm$ 1.4 & 84.3 $\pm$ 0.8 & 80.5 $\pm$ 0.7 & 87.6 $\pm$ 0.3 \\
           & \checkmark &            & 74.8 $\pm$ 0.5 & 86.3 $\pm$ 0.4 & 82.9 $\pm$ 1.5 & 90.5 $\pm$ 0.7 \\
\checkmark & \checkmark &            & \textbf{75.0} $\pm$ 0.1 & 85.5 $\pm$ 0.2 & 84.9 $\pm$ 0.7 & 90.9 $\pm$ 0.6 \\
\cmidrule{1-7}
$\circ$    & $\circ$    & \checkmark & 68.7 $\pm$ 3.1 & 85.6 $\pm$ 0.5 & 79.2 $\pm$ 1.4 & 86.2 $\pm$ 0.4 \\
\checkmark &            & \checkmark & 68.0 $\pm$ 1.3 & 85.2 $\pm$ 0.6 & 82.3 $\pm$ 0.5 & 88.4 $\pm$ 0.8 \\
           & \checkmark & \checkmark & 70.8 $\pm$ 1.5 & \textbf{87.1} $\pm$ 0.4 & 85.8 $\pm$ 0.7 & 91.8 $\pm$ 0.4 \\
\checkmark & \checkmark & \checkmark & 73.8 $\pm$ 1.7 & 86.4 $\pm$ 0.8 & \textbf{86.4} $\pm$ 0.6 & \textbf{92.4} $\pm$ 0.4 \\
\midrule
\multicolumn{7}{l}{\textit{(b) Canonicalizer seeds}} \\
\checkmark &            & \checkmark & 68.7 $\pm$ 1.1 & 85.1 $\pm$ 1.0 & 82.2 $\pm$ 1.9 & 89.4 $\pm$ 0.6 \\
           & \checkmark & \checkmark & 72.5 $\pm$ 1.9 & 87.1 $\pm$ 0.4 & \textbf{84.8} $\pm$ 1.4 & 90.7 $\pm$ 1.2 \\
\checkmark & \checkmark & \checkmark & \textbf{75.4} $\pm$ 0.3 & \textbf{87.6} $\pm$ 1.9 & 84.4 $\pm$ 2.6 & \textbf{91.0} $\pm$ 1.1 \\
\bottomrule
\end{tabular}
}
\end{table*}

\noindent\textbf{Loss Terms.}
Table~\ref{tab:loss_ablation} covers all eight combinations of the three losses in block~(a), and we first remove one loss at a time from the full objective.
$\mathcal{L}_{\text{proto}}$ matters most: without it AUROC falls by 5.8 points at object level on Real3D-AD and 4.1 on Anomaly-ShapeNet, since nothing then ties separate instances of a category to one frame.
Dropping $\mathcal{L}_{\text{pair}}$ costs 3.0 points at object level on Real3D-AD and 0.6 on Anomaly-ShapeNet, while point level rises by 0.7 on the first, within one standard deviation of the full model, and falls by 0.6 on the second.
On Real3D-AD, the loss that holds the frame steady under defects buys detection accuracy rather than localization.
On Anomaly-ShapeNet, removing $\mathcal{L}_{\text{mp}}$ costs 1.5 points at both levels, but on Real3D-AD it raises object level by 1.2, inside the seed standard deviation of 1.7 of the full model, and lowers point level by 0.9.
The canonicalizer losses carry most of the object-level contribution, and the detector-side term adds to it on Anomaly-ShapeNet alone.
The remaining rows of block~(a) remove two or all three losses.
On Anomaly-ShapeNet, every further removal lowers O-AUROC, down to 77.2 when all three losses are removed.
On Real3D-AD, $\mathcal{L}_{\text{mp}}$ lowers O-AUROC by 2.9 to 4.8 points whenever a canonicalizer loss is missing, so its effect there depends on a fully trained canonicalizer.

Block~(b) retrains the canonicalizer with three seeds for the full model and for the two rows that remove one canonicalizer loss, so its standard deviations include the variation of canonicalizer training.
On Real3D-AD the ordering of block~(a) holds: O-AUROC falls by 6.7 points without $\mathcal{L}_{\text{proto}}$ and by 2.9 without $\mathcal{L}_{\text{pair}}$.
On Anomaly-ShapeNet the seed ranges of the three rows overlap, and removing $\mathcal{L}_{\text{proto}}$ lowers the mean by 2.2 points at object level and 1.6 at point level, while removing $\mathcal{L}_{\text{pair}}$ changes both by less than 0.5.

\noindent\textbf{Stability under Test-Set Reorientation.}
Both benchmarks deliver each test sample in the pose recorded in the dataset, so the results reported so far do not show what happens when an object arrives turned some other way.
We draw five random \mbox{SO(3)} rotations and re-evaluate the trained models, applying one rotation to the whole test set in each run.
No model is retrained, and the only difference between runs is the rotation.
The voxel downsampling that Real3D-AD receives happens once when the cache is built, so it precedes every rotation.
Table~\ref{tab:rotation_stability} reports the five runs, and for both methods the largest movement occurs on Real3D-AD, where CRU3D-AD changes by $0.26$ at object level and $0.05$ at point level, against $3.38$ and $2.06$ for MC3D-AD.
On Anomaly-ShapeNet CRU3D-AD changes by $0.16$ and $0.04$, against $2.47$ and $1.12$ for MC3D-AD.
This stability follows from scoring in a shared canonical frame, which makes the result independent of the input pose.

\begin{table*}[!tp]
\centering
\caption{Per-category O-AUROC (\%) on Anomaly-ShapeNet in the unified setting. \textbf{Bold} values indicate the best performance.}
\resizebox{\linewidth}{!}{
\begin{tabular}{l|ccccccccccc}
\toprule
\multicolumn{12}{c}{O-AUROC($\uparrow$)} \\
\midrule
Method & ashtray0 & bag0 & bottle0 & bottle1 & bottle3 & bowl0 & bowl1 & bowl2 & bowl3 & bowl4 & bowl5 \\
\midrule
Reg2Inv* & 91.4 & 31.4 & 54.3 & 73.7 & 64.8 & 57.0 & 64.8 & 67.0 & 45.6 & 51.1 & 42.5 \\
PASDF* & 62.4 & 66.7 & 61.4 & 75.1 & 56.8 & 54.8 & 39.3 & 44.4 & 54.1 & 65.2 & 61.4 \\
\revised{PO3AD*} & \revised{86.2} & \revised{75.7} & \revised{85.2} & \revised{86.3} & \revised{74.9} & \revised{66.7} & \revised{83.0} & \revised{84.1} & \revised{67.4} & \revised{90.7} & \revised{77.5} \\
MC3D-AD & 96.2 & 80.5 & 79.5 & 70.9 & 75.6 & 93.0 & \textbf{97.8} & 71.9 & 88.5 & 91.1 & 75.4 \\
SeDiR & 97.6 & 88.6 & 92.9 & 91.6 & \textbf{98.4} & 95.9 & 95.6 & 92.6 & 96.7 & \textbf{98.5} & \textbf{97.9} \\
CRU3D-AD (Ours) & 94.8 & 89.0 & 99.5 & \textbf{99.3} & 93.3 & 99.3 & 59.3 & 88.1 & 95.9 & 95.2 & 78.2 \\
CRU3D-AD w/ TTA (Ours) & \textbf{99.0} & \textbf{92.4} & \textbf{100.0} & 93.0 & 95.9 & \textbf{100.0} & 75.2 & \textbf{95.9} & \textbf{97.0} & 93.0 & 94.4 \\
\midrule\midrule
Method & bucket0 & bucket1 & cap0 & cap3 & cap4 & cap5 & cup0 & cup1 & eraser0 & headset0 & headset1 \\
\midrule
Reg2Inv* & 58.1 & 52.1 & 47.0 & 56.8 & 58.6 & 65.6 & 53.8 & 26.7 & 68.6 & 45.3 & 42.4 \\
PASDF* & 50.3 & 60.0 & 36.3 & 48.1 & 40.7 & 54.7 & 50.5 & 56.7 & 58.1 & 80.4 & 56.7 \\
\revised{PO3AD*} & \revised{73.3} & \revised{76.5} & \revised{90.7} & \revised{87.7} & \revised{86.3} & \revised{79.6} & \revised{75.7} & \revised{80.5} & \revised{96.2} & \revised{\textbf{89.3}} & \revised{81.9} \\
MC3D-AD & 89.8 & 78.4 & 79.3 & 70.1 & 83.5 & 76.1 & 74.3 & 95.2 & 77.6 & 86.2 & 88.6 \\
SeDiR & 91.1 & \textbf{93.3} & \textbf{98.5} & \textbf{98.9} & \textbf{99.6} & \textbf{87.4} & 99.5 & \textbf{100.0} & 66.7 & 84.9 & 89.0 \\
CRU3D-AD (Ours) & \textbf{98.7} & 82.9 & 94.8 & 78.6 & 74.4 & 77.2 & \textbf{100.0} & 88.6 & 99.1 & 83.6 & \textbf{94.3} \\
CRU3D-AD w/ TTA (Ours) & 97.1 & 84.8 & 88.9 & 77.5 & 88.4 & 82.5 & 99.5 & 91.9 & \textbf{100.0} & 82.7 & 93.3 \\
\midrule\midrule
Method & helmet0 & helmet1 & helmet2 & helmet3 & jar0 & phone & shelf0 & tap0 & tap1 & vase0 & vase1 \\
\midrule
Reg2Inv* & 50.7 & 63.8 & 64.1 & 45.2 & 50.0 & 45.2 & 42.3 & 64.2 & 53.0 & 41.7 & 38.1 \\
PASDF* & 46.4 & 51.4 & 50.4 & 62.7 & 57.6 & 77.1 & 37.2 & 60.0 & 52.2 & 78.8 & 46.7 \\
\revised{PO3AD*} & \revised{74.8} & \revised{58.6} & \revised{80.0} & \revised{70.3} & \revised{67.6} & \revised{72.9} & \revised{56.5} & \revised{64.8} & \revised{64.1} & \revised{91.2} & \revised{69.0} \\
MC3D-AD & 67.2 & \textbf{100.0} & 60.9 & 97.9 & 97.1 & 91.9 & 84.1 & \textbf{94.5} & \textbf{97.0} & 82.1 & 85.7 \\
SeDiR & \textbf{96.5} & \textbf{100.0} & \textbf{87.0} & \textbf{100.0} & \textbf{100.0} & 90.5 & \textbf{88.7} & 92.7 & 89.3 & 88.8 & \textbf{97.1} \\
CRU3D-AD (Ours) & 77.4 & 91.4 & 83.5 & 82.7 & 99.5 & \textbf{99.1} & 82.0 & 59.4 & 60.4 & 96.2 & 85.7 \\
CRU3D-AD w/ TTA (Ours) & 89.0 & 92.4 & 79.4 & 86.4 & 99.5 & 98.1 & 76.2 & 66.7 & 75.9 & \textbf{97.5} & 90.5 \\
\midrule\midrule
Method & vase2 & vase3 & vase4 & vase5 & vase7 & vase8 & vase9 & \multicolumn{4}{|c}{Average} \\
\midrule
Reg2Inv* & 45.2 & 53.3 & 50.9 & 47.1 & 65.2 & 77.3 & 51.8 & \multicolumn{4}{|c}{54.2} \\
PASDF* & 49.0 & 49.7 & 37.9 & 40.7 & 39.5 & 39.1 & 50.3 & \multicolumn{4}{|c}{54.0} \\
\revised{PO3AD*} & \revised{68.6} & \revised{79.1} & \revised{67.3} & \revised{74.8} & \revised{81.0} & \revised{80.0} & \revised{82.4} & \multicolumn{4}{|c}{\revised{77.5}} \\
MC3D-AD & 92.9 & 76.1 & 87.6 & \textbf{97.6} & 93.8 & 67.0 & 73.6 & \multicolumn{4}{|c}{84.2} \\
SeDiR & 97.6 & 78.8 & \textbf{92.4} & 94.8 & \textbf{100.0} & 87.3 & \textbf{94.2} & \multicolumn{4}{|c}{\textbf{93.3}} \\
CRU3D-AD (Ours) & \textbf{100.0} & \textbf{84.5} & 71.2 & 78.6 & 93.3 & \textbf{90.6} & 82.1 & \multicolumn{4}{|c}{87.0} \\
CRU3D-AD w/ TTA (Ours) & 99.0 & 79.4 & 61.5 & 80.5 & 91.9 & 88.5 & 91.2 & \multicolumn{4}{|c}{89.2} \\
\bottomrule
\end{tabular}
}
\label{tab:asn_o_unified}
\end{table*}

\begin{figure*}[!tp]
    \centering
    \includegraphics[width=0.95\linewidth]{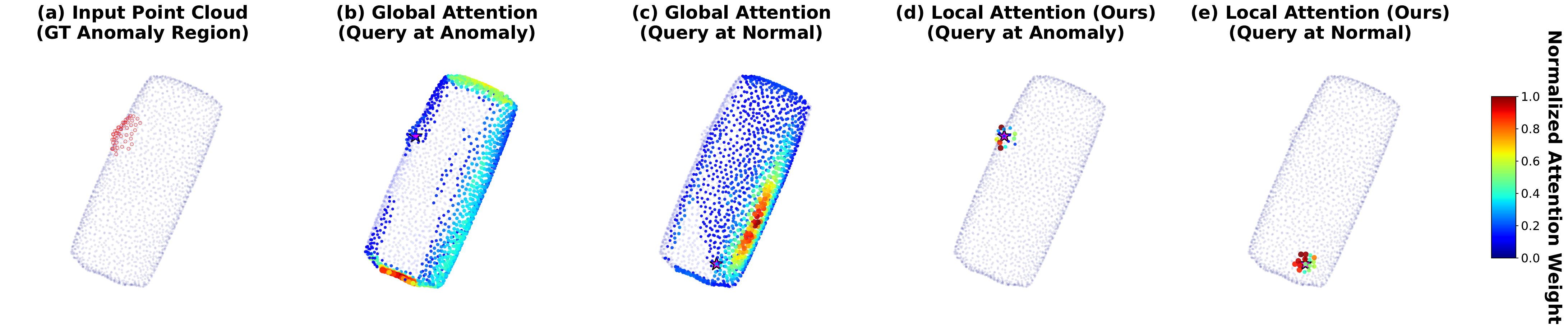}
    \caption{\textbf{Effectiveness of the Local Attention module.} The attention weight distributions are visualized for both anomalous and normal query points. While the standard global attention (b, c) is easily distracted by distant, irrelevant points and fails to highlight the defect, our local attention module (d, e) confines high attention weights to the actual anomaly boundary (a).}
    \label{fig:attn_compare}
\end{figure*}

\begin{table*}[!tp]
    \centering
    \caption{Detailed efficiency comparison on the Real3D-AD dataset. To ensure a fair comparison, we report the maximum inference latency and peak memory footprint recorded over 100 iterations. The total latency represents the true end-to-end time encompassing necessary pre-processing steps and the model forward pass.}
    \begin{tabular}{l|cc|c|c}
        \toprule
        \multirow{2}{*}{Method} & \multicolumn{3}{c|}{Latency (ms)} & \multirow{2}{*}{Peak Memory (MB)} \\
        \cline{2-4}
        & Pre-processing & Inference & Total & \\
        \midrule
        PASDF & 2,405 & 579,807 & 582,212 & 2695.28 \\
        Reg2Inv & 146 & 97,626 & 97,772 & 3145.26 \\
        MC3D-AD & 46 & 1466 & 1,512 & 4011.95 \\
        \midrule
        CRU3D-AD (Ours) & 415 & 111 & 526 & 1197.98 \\
        \bottomrule
    \end{tabular}
    \label{tab:efficiency_breakdown}
\end{table*}

\noindent\textbf{Effectiveness of Structured Synthetic Anomalies.}
We replace our structured operators with a Gaussian noise perturbation and retrain the detector.
As presented in Table~\ref{tab:synthetic_noise}, Gaussian noise degrades O-AUROC by 7.0 and P-AUROC by 17.3.
Isotropic noise displaces points in random directions, whereas our operators displace them along the surface normal and reproduce the bulges, dents, and scratches that the benchmark contains.

\noindent\textbf{Local Attention versus Global Attention.}
Figure~\ref{fig:attn_compare} contrasts the attention weights of the two designs at an anomalous query point and at a normal one.
Global attention spreads weight over distant points that share no local structure with the query, so the defect boundary receives no more weight than the rest of the surface.
Local attention instead restricts the receptive field to the $k$-nearest neighbors and concentrates weight on that boundary.
This is consistent with the ablation in Table~2: the diluted global response preserves the ordering of point scores, which point-level AUROC measures, but flattens the peaks that the object score averages.

\noindent\textbf{Local Neighborhood Size.}
Table~\ref{tab:knn_ablation} varies $k$ while every other setting is held fixed.
The two values follow from how each benchmark is acquired rather than from this ablation.
Anomaly-ShapeNet supplies complete synthetic shapes, while Real3D-AD supplies single-view scans whose partial surfaces favor a tighter neighborhood.
The ablation is consistent with both settings.
On Anomaly-ShapeNet $k=64$ is the only value at the top on both metrics, tied with $k=16$ at object level and alone at point level.
On Real3D-AD the two metrics disagree, and the object-level gap favoring $k=32$ is three times the point-level gap favoring $k=64$.

\section{Canonical Frame Analysis}
\label{app:frame}
\revised{We measure the residual angle between two point clouds in their canonical frames as the extra rotation that best overlaps them, found by ICP from 33 initial rotations.
To avoid counting the symmetry of an object as error, we take the smallest angle among the near-optimal solutions, whose Chamfer distance lies within 5\% of the best.}

\noindent\textbf{\revised{Consistency across samples.}}
\revised{For each category, we take the median residual over its sample pairs and average this value over categories.
On the complete training shapes of Anomaly-ShapeNet, replacing random weights with learned ones lowers the residual from 31.6$^\circ$ to 12.4$^\circ$.
On its test set, the residual of normal--normal and normal--anomalous pairs is 107.2$^\circ$ and 103.8$^\circ$ in the benchmark poses, 27.6$^\circ$ and 25.8$^\circ$ with random weights, and 8.2$^\circ$ and 9.2$^\circ$ with learned weights.
Real defects therefore leave the frame almost unchanged.
On the complete training shapes of Real3D-AD, the same replacement lowers the residual from 68.4$^\circ$ to 46.5$^\circ$.
Its test scans, however, are single views that often capture different sides of an object.
The rotation that best overlaps two such scans need not align their object frames, so we leave them out of this analysis.}

\noindent\textbf{\revised{Stability under defects.}}
\revised{To measure how far a defect moves the frame of the same object, we add one or four synthetic defects, generated as for $\mathcal{L}_{\text{pair}}$, to normal samples and compute the residual between each sample and its defective copy.
In every column of Table~\ref{tab:frame_defect}, both numbers are lower with learned weights than with random weights, so the learned frame moves less under defects.}

\begin{table}[t]
\centering
\caption{\revised{Frame change under synthetic defects. Entries give the residual angle between a normal sample and its defective copy as median ($^\circ$) / share of pairs above 10$^\circ$ (\%). Each category contributes eight normal samples with two copies each. The percentage beside each defect count is the median fraction of points that the defects alter.}}
\label{tab:frame_defect}
\resizebox{\linewidth}{!}{
\begin{tabular}{l cc cc}
\toprule
& \multicolumn{2}{c}{Anomaly-ShapeNet} & \multicolumn{2}{c}{Real3D-AD} \\
\cmidrule(lr){2-3}\cmidrule(lr){4-5}
Canonicalizer & 1 defect (1.6\%) & 4 defects (8.1\%) & 1 defect (0.4\%) & 4 defects (2.7\%) \\
\midrule
Random weights & 6.3 / 40.0 & 22.0 / 72.0 & 2.5 / 20.8 & 10.1 / 50.0 \\
Learned (ours) & \textbf{2.6} / \textbf{19.5} & \textbf{7.4} / \textbf{40.9} & \textbf{1.0} / \textbf{12.5} & \textbf{4.8} / \textbf{33.3} \\
\bottomrule
\end{tabular}}
\end{table}

\noindent\textbf{\revised{Symmetric categories.}}
\revised{For a symmetric shape, ICP finds several near-optimal solutions, so we use their number as a proxy for symmetry.
We count them for each pair of Anomaly-ShapeNet test samples in the benchmark poses and call a category ambiguous when its median count exceeds four.
This marks 18 of the 40 categories, including bottles, bowls, and vases.
On the ambiguous categories, the learned canonicalizer still outperforms random weights, by a margin similar to that on the other categories (Table~\ref{tab:frame_symmetry}).}

\begin{table}[t]
\centering
\caption{\revised{O-AUROC / P-AUROC (\%) on Anomaly-ShapeNet, split by symmetry ambiguity. Both rows use the checkpoints of Table~\ref{tab:ablation}.}}
\label{tab:frame_symmetry}
\begin{tabular}{l cc}
\toprule
Canonicalizer & Ambiguous (18) & Others (22) \\
\midrule
Random weights & 76.4 / 84.7 & 81.3 / 88.1 \\
Learned (ours) & \textbf{84.3} / \textbf{90.6} & \textbf{89.3} / \textbf{93.3} \\
\bottomrule
\end{tabular}
\end{table}

\section{Qualitative Results}

\noindent\textbf{Canonicalization Results.}
Figure~\ref{fig:canon_alignment} shows what the canonicalizer does to the input pose.
The benchmark delivers the samples of a category in unrelated orientations, and after canonicalization the six samples of each category face the same way.
The three defective samples land in that same frame, and the red region sits at a different place on each of them, so the frame is set by the object rather than by the defect.
These are the two conditions that the prototype loss and the pairing loss are meant to enforce.

\noindent\textbf{Anomaly Localization.}
Figure~\ref{fig:visual_appendix} compares anomaly localization on both benchmarks.
No anomaly detection checkpoint has been released for MC3D-AD, so we trained it with the authors' code, and part of the gap visible in Figure~\ref{fig:visual_appendix} may come from that reproduction.
Across both benchmarks the response of CRU3D-AD concentrates on the annotated region and follows its shape.
MC3D-AD instead predicts anomalies across wide portions of the object, which is consistent with scoring group tokens rather than individual points.
Figure~\ref{fig:visual_reg2inv} adds Reg2Inv~\citep{yu2025registration} as a third method on six categories, each in its original test pose.
Reg2Inv misses the ground-truth region on Real3D-AD, and its prediction breaks into fragments on Anomaly-ShapeNet.
CRU3D-AD predicts a single compact region that overlaps the ground truth in every column.
Its shape also follows the ground-truth region, recovering the two separate spots on the gemstone and the striped patch on the jar.

The remaining errors are false positives on normal geometry that is locally unusual.
On Real3D-AD, duck and shell show some response outside the annotated region.
The single-view acquisition of this benchmark leaves sensor noise and incomplete surfaces that raise the scores of normal regions.
On Anomaly-ShapeNet, our method localizes helmet0 and tap0 more tightly than MC3D-AD, but scores still rise along thin flanges and protruding parts, where a local neighborhood covers a sharp change in surface orientation.

\begin{figure*}[!tp]
    \centering
    \includegraphics[width=0.9\linewidth]{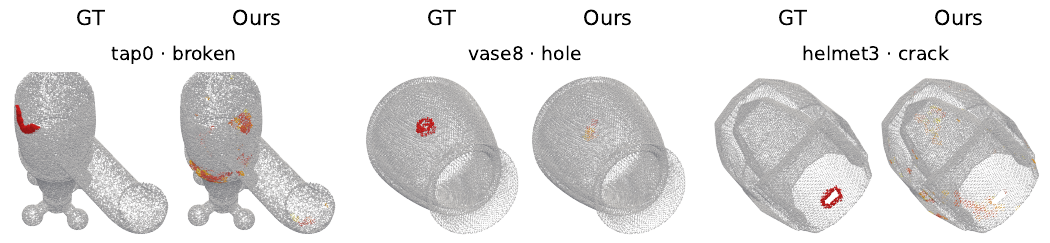}
    \caption{\revised{Representative failure cases of CRU3D-AD on Anomaly-ShapeNet. The two panels of each sample show the ground truth and our prediction and share one camera. On tap0, the response falls on regions away from the broken part. On vase8 and helmet3, only part of the hole and of the crack is highlighted. In all three samples, the object score does not exceed the median score of the normal samples of the category. Only points scoring above $0.5$ after per-sample min-max normalization are highlighted.}}
    \label{fig:failure_cases}
\end{figure*}

\begin{figure*}[!tp]
    \centering
    \includegraphics[width=0.95\linewidth]{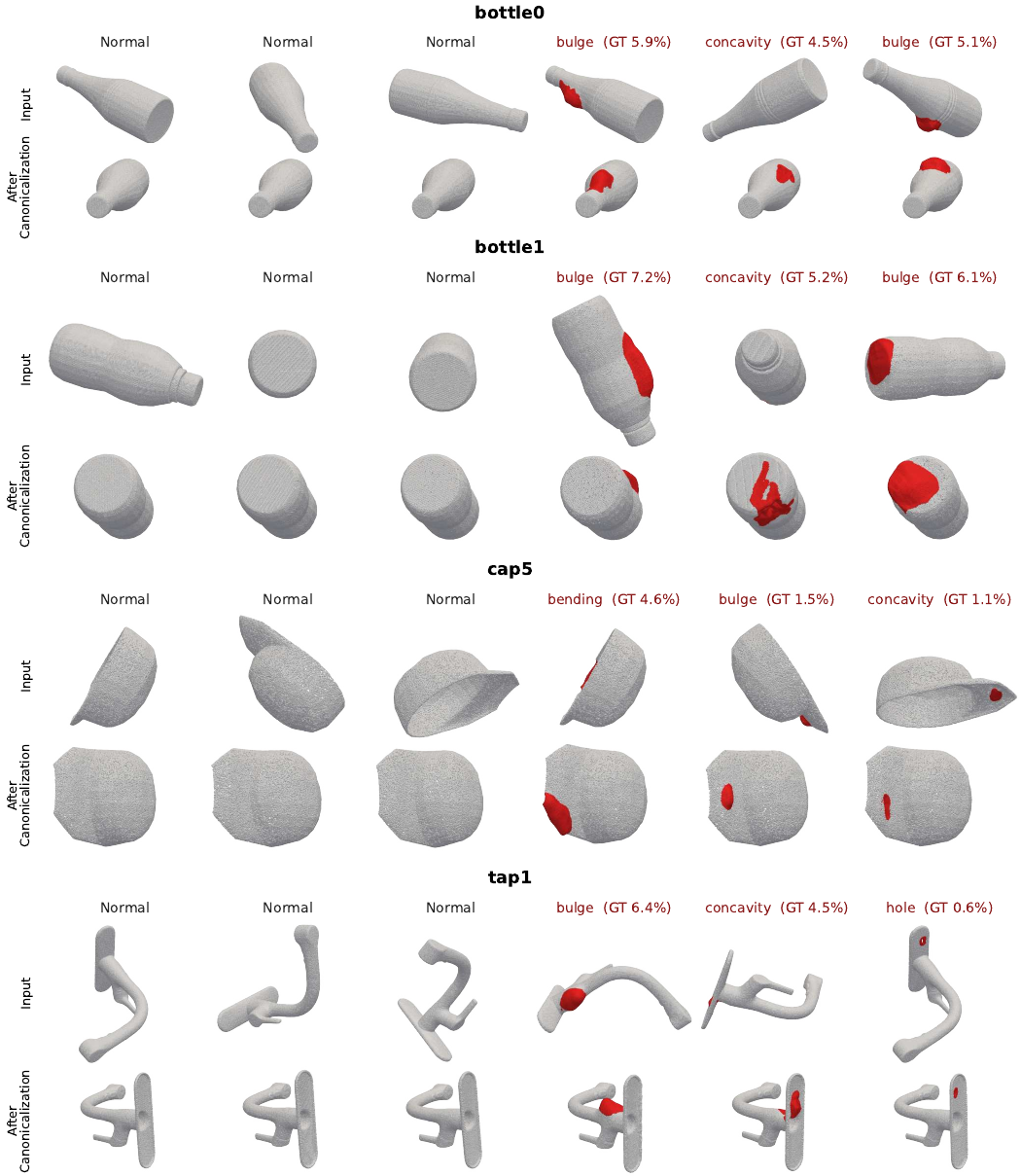}
    \caption{Effect of the canonicalizer on Anomaly-ShapeNet categories. For each category the top row shows six test samples in the pose provided by the benchmark, and the bottom row shows the same samples after our canonicalizer. All six panels within a row share one camera, so any difference in appearance along a row is a difference in frame. The first three samples of each category are normal and the last three carry a real defect. Ground-truth anomalous points are shown in red, and the percentage beside each defect type is the fraction of points that the ground truth labels anomalous. The canonical frame stays the same whether or not a defect is present.}
    \label{fig:canon_alignment}
\end{figure*}

\begin{figure*}[!tp]
    \centering
    \includegraphics[width=0.9\linewidth]{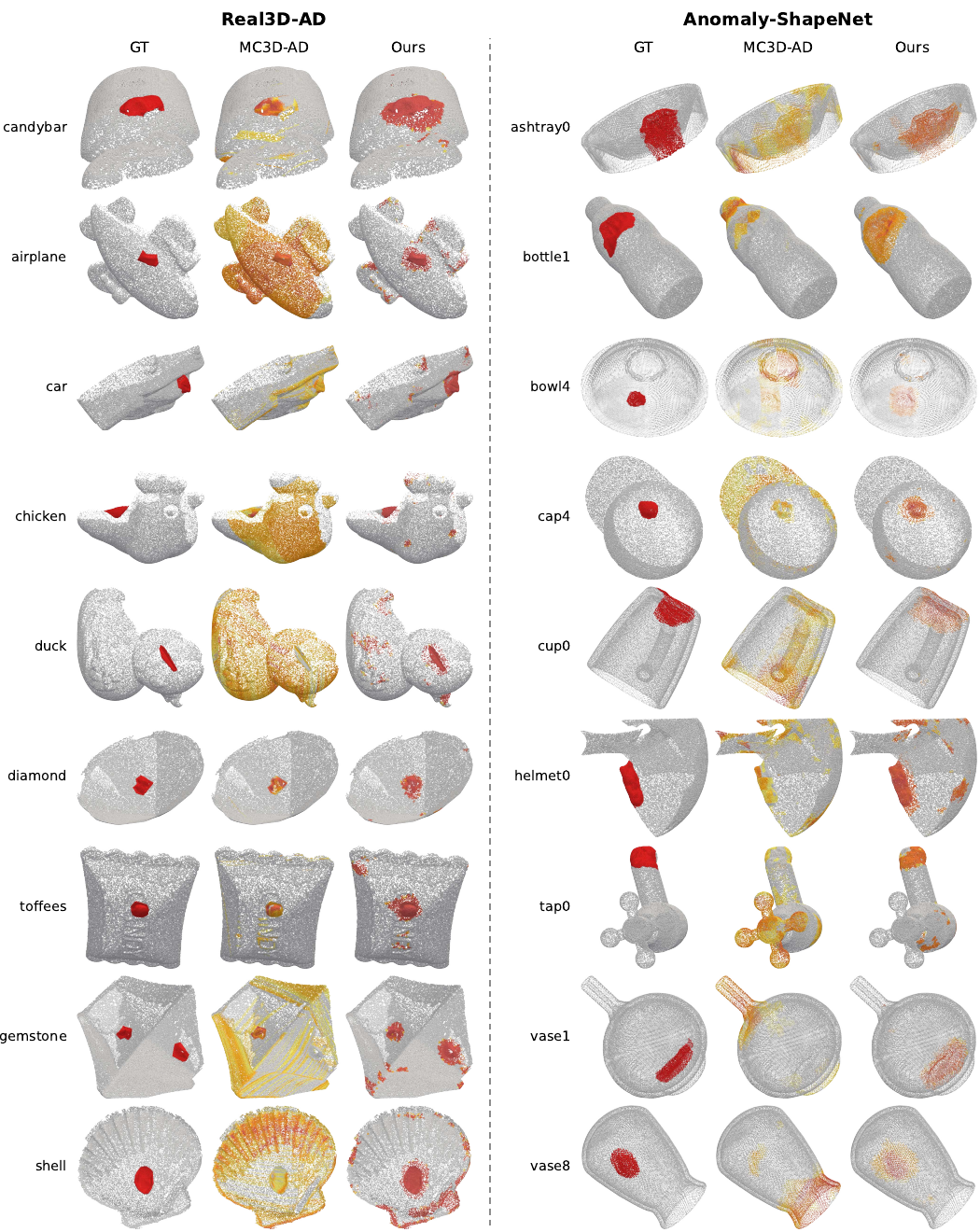}
    \caption{Qualitative comparison of anomaly localization in the unified setting. Each row is one category, with Real3D-AD on the left and Anomaly-ShapeNet on the right, and each half shows the ground truth, MC3D-AD~\citep{cheng2025mc3d}, and our method~(CRU3D-AD). Within a row the three panels share one camera, chosen per sample so that the annotated region faces the viewer. Ground-truth anomalous points are shown in red. For the two prediction panels, only points scoring above $0.5$ after per-sample min-max normalization are highlighted, from orange to red with increasing score.}
    \label{fig:visual_appendix}
\end{figure*}

\begin{figure*}[!tp]
    \centering
    \includegraphics[width=0.9\linewidth]{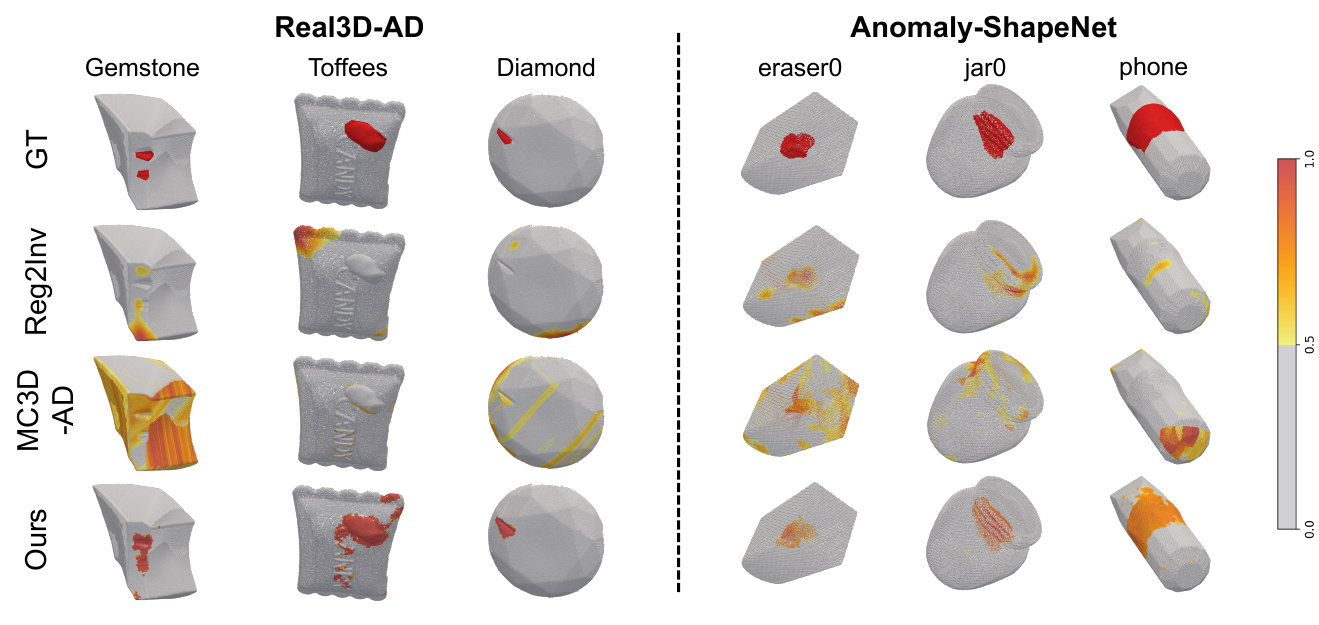}
    \caption{Qualitative comparison of anomaly localization in the unified setting. Rows show the ground truth and the predictions of Reg2Inv~\citep{yu2025registration}, MC3D-AD~\citep{cheng2025mc3d}, and our method~(CRU3D-AD) on Real3D-AD (left) and Anomaly-ShapeNet (right). Only points scoring above $0.5$ after per-sample min-max normalization are highlighted.}
    \label{fig:visual_reg2inv}
    \vspace{-1.2em}
\end{figure*}

\noindent\textbf{\revised{Failure Analysis.}}
\revised{Anomaly-ShapeNet labels every anomalous sample with its defect type, so Table~\ref{tab:failure_types} reports the results by type.
The detector is trained only with synthetic bulges, dents, and scratches.
Bending is not synthesized, yet the detector handles it well, with 98.1 O-AUROC and 97.0 P-AUROC.
Broken, crack, and hole defects are not synthesized either, and the detector still localizes them at 62.8 to 68.9 P-AUROC.
This is lower than on the synthesized types, where P-AUROC is 88 or higher.
Their O-AUROC is also low, at 52.2 to 69.0.
PO3AD$^{*}$, which is also trained on synthesized anomalies, is weak on the same three types, with 50.3 to 56.3 O-AUROC.
It exceeds CRU3D-AD only on broken defects, at both levels.
Figure~\ref{fig:failure_cases} shows three representative failure cases of CRU3D-AD.
On tap0, the response falls on regions away from the broken part.
On vase8 and helmet3, part of the hole and of the crack is highlighted, but the object score stays at the level of normal samples.
This gap on broken, crack, and hole defects is a limitation of training with synthetic anomalies.}

\revised{Scratches are synthesized in training, yet their O-AUROC of 67.4 lies in the same range as that of broken, crack, and hole defects and far below that of bulges (93.1) and concavities (89.9).
PO3AD$^{*}$ is also weak on scratches, with 56.5 O-AUROC and 72.2 P-AUROC.
The P-AUROC of CRU3D-AD on scratches is 88.1, only about five points lower than on bulges and concavities, so most of the gap is at the object level.
One reason is that real scratches are small, with a median of 0.89\% of their points labeled anomalous, against 2.76\% for bulges and 1.92\% for concavities.
However, size alone does not explain the gap.
In the quarter of anomalous samples with the smallest fraction of anomalous points, scratches are about as small as bulges and concavities, with medians of 0.69\% and 0.73\%.
Even in this group, the object score stays at or below the median score of the normal samples of their category for 33.3\% of the scratches and for 14.0\% of the bulges and concavities.
Another reason is that the synthesized scratches match real ones less closely.
Figure~\ref{fig:synth_realism} shows that they are rougher than real scratches, while the synthesized bulges and dents follow the real curvature distribution closely.
A detector trained on the synthesized scratches may therefore respond less strongly to the smoother real ones and give them lower object scores.}

\begin{table}[t]
\centering
\caption{\revised{Results on Anomaly-ShapeNet by defect type (AUROC \%). For each type, AUROC is computed per category from the anomalous samples of that type and the normal samples of the category, and then averaged over the categories that contain the type. A check mark means that the type is synthesized during the training of CRU3D-AD.}}
\label{tab:failure_types}
\begin{tabular}{l c c cc cc}
\toprule
 & & & \multicolumn{2}{c}{PO3AD$^{*}$} & \multicolumn{2}{c}{CRU3D-AD} \\
\cmidrule(lr){4-5}\cmidrule(l){6-7}
Defect type & Synthesized & Samples & O-AUROC & P-AUROC & O-AUROC & P-AUROC \\
\midrule
bulge     & \checkmark & 280 & 82.1 & 88.4 & \textbf{93.1} & \textbf{93.5} \\
concavity & \checkmark & 280 & 83.3 & 91.9 & \textbf{89.9} & \textbf{93.6} \\
scratch   & \checkmark & 45  & 56.5 & 72.2 & \textbf{67.4} & \textbf{88.1} \\
bending   &            & 8   & 95.7 & 90.8 & \textbf{98.1} & \textbf{97.0} \\
broken    &            & 36  & \textbf{54.1} & \textbf{70.6} & 52.2 & 65.8 \\
crack     &            & 25  & 50.3 & 43.1 & \textbf{69.0} & \textbf{68.9} \\
hole      &            & 38  & 56.3 & 54.6 & \textbf{64.0} & \textbf{62.8} \\
\bottomrule
\end{tabular}
\end{table}

\begin{table}[t]
\centering
\caption{\revised{Average time per test sample (s) over the five rotation seeds of Table~\ref{tab:rot_persample}. The all-template time is estimated as one registration to the own-category template plus one registration to each of the other 39 or 11 templates. CRU3D-AD uses no template, and its time is measured with batches of 8 samples in the canonicalizer and 4 in the scorer. For PASDF, retries with a template of another category are capped at three, so those times are lower bounds.}}
\label{tab:template_selection}
\resizebox{\linewidth}{!}{
\begin{tabular}{l l ccccc}
\toprule
Dataset & Method
& \shortstack{Own-category\\template (s)}
& \shortstack{Other-category\\template (s)}
& \shortstack{All templates,\\estimated (s)}
& \shortstack{All templates /\\own-category template}
& \shortstack{All templates /\\CRU3D-AD} \\
\midrule
\multirow{3}{*}{\shortstack[l]{Anomaly-ShapeNet\\(40 categories)}}
& Reg2Inv  & 30.2 & 57.6 & 2,278 & 75$\times$  & 1,330$\times$ \\
& PASDF    & 17.9 & 63.8 & 2,508 & 140$\times$ & 1,460$\times$ \\
& CRU3D-AD & --   & --   & 1.7 (measured) & -- & -- \\
\midrule
\multirow{3}{*}{\shortstack[l]{Real3D-AD\\(12 categories)}}
& Reg2Inv  & 19.8 & 49.3  & 562   & 28$\times$ & 510$\times$ \\
& PASDF    & 83.3 & 407.0 & 4,560 & 55$\times$ & 4,120$\times$ \\
& CRU3D-AD & --   & --    & 1.1 (measured) & -- & -- \\
\bottomrule
\end{tabular}}
\end{table}

\section{Computational Efficiency}
We compare the computational efficiency of CRU3D-AD against the baselines on Real3D-AD, whose scans are the denser of the two benchmarks and therefore the more demanding to process.
All latencies and peak memory are measured on a single NVIDIA RTX A6000, reporting the maximum over 100 iterations after 10 warm-up runs.
Table~\ref{tab:efficiency_breakdown} separates pre-processing from the model forward pass.
PASDF~\citep{zheng2025bridging} and Reg2Inv~\citep{yu2025registration} spend 580 s and 98 s per sample on iterative optimization and registration.
MC3D-AD~\citep{cheng2025mc3d} is far faster at 1512 ms in total, but peaks at 4012 MB of memory.
CRU3D-AD requires 415 ms for pre-processing and 111 ms for the forward pass, 526 ms end to end, at 1198 MB of peak memory, the lowest among the compared methods.
The remaining cost is therefore dominated by point-cloud preparation rather than by the network.

\revised{Without the category of a test sample, Reg2Inv and PASDF can register the sample to the template of every training category and keep the template with the lowest registration residual.
We measure this residual as the directed Chamfer distance from the registered test sample to the template.
PASDF computes this distance during registration, and for Reg2Inv we compute it from the estimated transformation.
The residual usually identifies the right category.
In the runs of Table~\ref{tab:rot_persample}, the residual was lower with the own-category template than with a randomly drawn template of another category for 99.9\% of the samples on both benchmarks with Reg2Inv.
With PASDF, the share is 99.8\% on Anomaly-ShapeNet and 99.7\% on Real3D-AD.
The selection, however, needs one registration per training category for every test sample, 40 on Anomaly-ShapeNet and 12 on Real3D-AD.
Each registration to a template of another category also takes longer than one to the own-category template.
Using the average times in Table~\ref{tab:template_selection}, recorded in the same runs, we estimate that the selection makes Reg2Inv and PASDF 28 to 140 times slower than with a known category and 510 to 4,120 times slower than CRU3D-AD.
A cheaper selection would reduce these factors, but every test sample would still need at least one registration with a per-category model.
Even with the category known, the end-to-end latency in Table~\ref{tab:efficiency_breakdown} is up to 97.8~s per sample for Reg2Inv and 582~s for PASDF, whereas CRU3D-AD has no category step.}

\begin{table*}[!tp]
\centering
\caption{Comparative analysis of AUROC results (\%) for localization and detection tasks on Real3D-AD. Methods marked with * indicate that they were trained and evaluated in a unified setting. \textbf{Bold} denotes the best score within the unified setting.}
\resizebox{\linewidth}{!}{
\begin{tabular}{c|l|ccccccc}
\toprule
\multicolumn{9}{c}{O-AUROC($\uparrow$) / P-AUROC($\uparrow$)} \\
\midrule
Type & Method & Airplane & Car & Candy & Chicken & Diamond & Duck & Fish \\
\midrule
\multirow{13}{*}{Single} 
 & BTF(RAW) & 73.0/56.4 & 64.7/64.7 & 53.9/73.5 & 78.9/60.9 & 70.7/56.3 & 69.1/60.1 & 60.2/51.4 \\
 & BTF(FPFH) & 52.0/73.8 & 56.0/70.8 & 63.0/86.4 & 43.2/73.5 & 54.5/88.2 & 78.4/87.5 & 54.9/70.9 \\
 & M3DM & 43.4/54.7 & 54.1/60.2 & 55.2/67.9 & 68.3/67.8 & 60.2/60.8 & 43.3/66.7 & 54.0/60.6 \\
 & M3DM(PointBERT) & 40.7/52.3 & 50.6/59.3 & 44.2/68.2 & 67.3/79.0 & 62.7/59.4 & 46.6/66.8 & 55.6/58.9 \\
 & PatchCore(FPFH) & 88.2/56.2 & 59.0/75.4 & 54.1/78.0 & 83.7/42.9 & 57.4/82.8 & 54.6/26.4 & 67.5/82.9 \\
 & PatchCore(FPFH+Raw) & 84.8/55.6 & 77.7/74.0 & 62.6/74.9 & 85.3/55.8 & 78.4/85.4 & 62.8/65.8 & 83.7/78.1 \\
 & PatchCore(PMAE) & 72.6/56.9 & 49.8/60.9 & 66.3/62.7 & 82.7/72.9 & 78.3/71.8 & 48.9/52.8 & 63.0/71.7 \\
 & CPMF & 70.1/61.8 & 55.1/83.6 & 55.2/73.4 & 50.4/55.9 & 52.3/75.3 & 58.2/71.9 & 55.8/98.8 \\
 & Reg3D-AD & 71.6/63.1 & 69.7/71.8 & 68.5/72.4 & 85.2/67.6 & 90.0/83.5 & 58.4/50.3 & 91.5/82.6 \\
 & Group3AD & 74.4/63.6 & 72.8/74.5 & 84.7/73.8 & 78.6/75.9 & 93.2/86.2 & 67.9/63.1 & 97.6/83.6 \\
 & ISMP & 85.8/75.3 & 73.1/83.6 & 85.2/90.7 & 71.4/79.8 & 94.8/92.6 & 71.2/87.6 & 94.5/88.6 \\
 & Reg2Inv & 81.8/92.3 & 75.8/94.4 & 100.0/96.9 & 94.4/91.0 & 100.0/97.9 & 75.0/93.7 & 67.2/84.6 \\
 & PASDF & 62.8/77.7 & 95.9/80.2 & 78.8/54.6 & 73.9/76.8 & 89.4/69.9 & 65.8/78.2 & 98.9/83.7 \\
\midrule
\multirow{8}{*}{Unified}
 & ISMP* & 62.9/45.5 & 35.5/46.7 & 39.3/43.5 & 43.7/51.8 & 35.0/42.3 & 56.8/43.3 & 51.2/51.2 \\
 & Reg2Inv* & \textbf{95.3}/\textbf{97.0} & 46.8/70.4 & 48.4/57.6 & 46.2/57.2 & 61.8/53.0 & 47.7/68.7 & 52.1/61.9 \\
 & PASDF* & 50.5/45.3 & 49.7/46.4 & 52.4/50.3 & 40.4/45.7 & 55.9/55.8 & 57.4/51.7 & 40.5/49.8 \\
 & \revised{PO3AD*} & \revised{54.7/70.9} & \revised{53.1/65.5} & \revised{59.8/57.4} & \revised{\textbf{75.2}/79.2} & \revised{79.6/90.0} & \revised{78.8/69.3} & \revised{76.5/76.3} \\
 & MC3D-AD & 85.0/62.8 & 74.9/81.9 & 83.0/91.0 & 71.5/64.0 & 95.5/94.2 & 83.1/82.2 & 86.5/93.2 \\
 & SeDiR & 86.0/66.6 & \textbf{78.3}/90.8 & 81.9/95.1 & 72.9/63.2 & 94.8/\textbf{97.7} & \textbf{86.2}/83.4 & \textbf{93.8}/\textbf{96.7} \\
 & CRU3D-AD (Ours) & 68.4/83.5 & 74.5/90.4 & 85.2/95.6 & 74.0/81.5 & 97.6/92.7 & 73.1/87.8 & 76.6/87.5 \\
 & CRU3D-AD w/ TTA (Ours) & 70.3/84.0 & 76.5/\textbf{92.2} & \textbf{87.2}/\textbf{96.8} & 73.2/\textbf{83.1} & \textbf{98.6}/95.7 & 79.9/\textbf{88.8} & 80.2/90.6 \\
\midrule\midrule
Type & Method & Gemstone & Seahorse & Shell & Starfish & Toffees & \multicolumn{2}{|c}{Average} \\
\midrule
\multirow{13}{*}{Single} 
 & BTF(RAW) & 68.6/59.7 & 59.6/52.0 & 39.6/48.9 & 53.0/39.2 & 70.3/62.3 & \multicolumn{2}{|c}{63.5/57.1} \\
 & BTF(FPFH) & 64.8/89.1 & 77.9/51.2 & 75.4/57.1 & 57.5/50.1 & 46.2/81.5 & \multicolumn{2}{|c}{60.3/73.3} \\
 & M3DM & 64.4/67.4 & 49.5/56.0 & 69.4/73.8 & 55.1/53.2 & 45.0/68.2 & \multicolumn{2}{|c}{55.2/63.1} \\
 & M3DM(PointBERT) & 61.7/64.6 & 49.4/57.4 & 57.7/73.2 & 52.8/56.3 & 56.2/67.7 & \multicolumn{2}{|c}{53.8/63.6} \\
 & PatchCore(FPFH) & 37.0/91.0 & 50.5/73.9 & 58.9/73.9 & 44.1/60.6 & 56.5/74.7 & \multicolumn{2}{|c}{59.3/68.2} \\
 & PatchCore(FPFH+Raw) & 35.9/53.9 & 76.7/80.8 & 66.3/75.3 & 47.1/61.3 & 57.0/54.9 & \multicolumn{2}{|c}{68.2/68.0} \\
 & PatchCore(PMAE) & 37.4/44.4 & 53.9/63.3 & 50.1/70.9 & 51.9/58.0 & 58.5/58.0 & \multicolumn{2}{|c}{59.4/62.0} \\
 & CPMF & 58.9/44.9 & 72.9/96.2 & 65.3/72.5 & 70.0/80.0 & 39.0/95.9 & \multicolumn{2}{|c}{58.6/75.8} \\
 & Reg3D-AD & 41.7/54.5 & 76.2/81.7 & 58.3/81.1 & 50.6/61.7 & 82.7/75.9 & \multicolumn{2}{|c}{70.4/70.5} \\
 & Group3AD & 53.9/56.4 & 84.1/82.7 & 58.5/79.8 & 56.2/62.5 & 79.6/80.3 & \multicolumn{2}{|c}{75.1/73.5} \\
 & ISMP & 46.8/85.7 & 72.9/81.3 & 62.3/83.9 & 66.0/64.1 & 84.2/89.5 & \multicolumn{2}{|c}{75.7/83.6} \\
 & Reg2Inv & 73.5/90.7 & 53.2/64.5 & 69.2/90.6 & 84.1/84.0 & 62.6/73.7 & \multicolumn{2}{|c}{78.0/87.8} \\
 & PASDF & 63.4/65.4 & 100.0/88.7 & 85.0/64.8 & 61.7/70.3 & 86.6/83.8 & \multicolumn{2}{|c}{80.2/74.5} \\
\midrule
\multirow{8}{*}{Unified}
 & ISMP* & 42.4/46.4 & 56.3/50.2 & 55.0/45.6 & 45.9/43.0 & 56.8/50.9 & \multicolumn{2}{|c}{48.4/46.7} \\
 & Reg2Inv* & 48.9/69.7 & 52.5/47.1 & 73.0/39.1 & 68.5/63.6 & 44.2/56.1 & \multicolumn{2}{|c}{57.1/61.8} \\
 & PASDF* & 53.0/47.4 & 48.5/48.3 & 56.2/50.7 & 55.2/52.9 & 54.3/50.1 & \multicolumn{2}{|c}{51.2/49.5} \\
 & \revised{PO3AD*} & \revised{63.7/58.9} & \revised{50.2/59.6} & \revised{58.4/78.1} & \revised{67.3/70.2} & \revised{64.5/70.3} & \multicolumn{2}{|c}{\revised{65.1/70.5}} \\
 & MC3D-AD & 56.0/45.8 & 71.6/65.9 & \textbf{80.3}/77.8 & 76.6/69.0 & 73.8/93.4 & \multicolumn{2}{|c}{78.2/76.8} \\
 & SeDiR & 62.7/54.7 & 67.4/\textbf{73.9} & 77.9/79.8 & \textbf{85.4}/\textbf{70.9} & 84.5/94.0 & \multicolumn{2}{|c}{\textbf{81.0}/80.6} \\
 & CRU3D-AD (Ours) & 65.5/89.7 & 72.8/66.0 & 75.3/89.1 & 60.3/67.2 & 82.0/95.2 & \multicolumn{2}{|c}{75.5/85.5} \\
 & CRU3D-AD w/ TTA (Ours) & \textbf{69.2}/\textbf{91.2} & \textbf{83.0}/66.2 & 78.1/\textbf{92.4} & 61.4/67.3 & \textbf{88.7}/\textbf{96.1} & \multicolumn{2}{|c}{78.9/\textbf{87.0}} \\
\bottomrule
\end{tabular}
}
\label{tab:real3d_auroc_full}
\end{table*}

\begin{table*}[t]
\centering
\caption{Per-category O-AUROC (\%) on Anomaly-ShapeNet in the single-category setting.}
\resizebox{\linewidth}{!}{
\begin{tabular}{l|ccccccccccc}
\toprule
\multicolumn{12}{c}{O-AUROC($\uparrow$)} \\
\midrule
Method & ashtray0 & bag0 & bottle0 & bottle1 & bottle3 & bowl0 & bowl1 & bowl2 & bowl3 & bowl4 & bowl5 \\
\midrule
BTF(RAW) & 57.8 & 41.0 & 59.7 & 51.0 & 56.8 & 56.4 & 26.4 & 52.5 & 38.5 & 66.4 & 41.7 \\
BTF(FPFH) & 42.0 & 54.6 & 34.4 & 54.6 & 32.2 & 50.9 & 66.8 & 51.0 & 49.0 & 60.9 & 69.9 \\
M3DM & 57.7 & 53.7 & 57.4 & 63.7 & 54.1 & 63.4 & 66.3 & 68.4 & 61.7 & 46.4 & 40.9 \\
PatchCore(FPFH) & 58.7 & 57.1 & 60.4 & 66.7 & 57.2 & 50.4 & 63.9 & 61.5 & 53.7 & 49.4 & 55.8 \\
PatchCore(PMAE) & 59.1 & 60.1 & 51.3 & 60.1 & 65.0 & 52.3 & 62.9 & 45.8 & 57.9 & 50.1 & 59.3 \\
CPMF & 35.3 & 64.3 & 52.0 & 48.2 & 40.5 & 78.3 & 63.9 & 62.5 & 65.8 & 68.3 & 68.5 \\
Reg3D-AD & 59.7 & 70.6 & 48.6 & 69.5 & 52.5 & 67.1 & 52.5 & 49.0 & 34.8 & 66.3 & 59.3 \\
Reg2Inv & 90.0 & 100.0 & 100.0 & 100.0 & 100.0 & 100.0 & 80.7 & 65.6 & 58.5 & 85.2 & 81.8 \\
PASDF & 100.0 & 99.5 & 100.0 & 100.0 & 100.0 & 100.0 & 94.8 & 100.0 & 100.0 & 93.3 & 91.2 \\
\midrule\midrule
Method & bucket0 & bucket1 & cap0 & cap3 & cap4 & cap5 & cup0 & cup1 & eraser0 & headset0 & headset1 \\
\midrule
BTF(RAW) & 61.7 & 32.1 & 66.8 & 52.7 & 46.8 & 37.3 & 40.3 & 52.1 & 52.5 & 37.8 & 51.5 \\
BTF(FPFH) & 40.1 & 63.3 & 61.8 & 52.2 & 52.0 & 58.6 & 58.6 & 61.0 & 71.9 & 52.0 & 49.0 \\
M3DM & 30.9 & 50.1 & 55.7 & 42.3 & 77.7 & 63.9 & 53.9 & 55.6 & 62.7 & 57.7 & 61.7 \\
PatchCore(FPFH) & 46.9 & 55.1 & 58.0 & 45.3 & 75.7 & 79.0 & 60.0 & 58.6 & 65.7 & 58.3 & 63.7 \\
PatchCore(PMAE) & 59.3 & 56.1 & 58.9 & 47.6 & 72.7 & 53.8 & 61.0 & 55.6 & 67.7 & 59.1 & 62.7 \\
CPMF & 48.2 & 60.1 & 60.1 & 55.1 & 55.3 & 69.7 & 49.7 & 49.9 & 68.9 & 64.3 & 45.8 \\
Reg3D-AD & 61.0 & 75.2 & 69.3 & 72.5 & 64.3 & 46.7 & 51.0 & 53.8 & 34.3 & 53.7 & 61.0 \\
Reg2Inv & 81.3 & 90.2 & 65.9 & 86.3 & 68.1 & 90.2 & 73.3 & 93.3 & 100.0 & 100.0 & 84.3 \\
PASDF & 96.8 & 77.5 & 85.2 & 64.9 & 64.6 & 85.3 & 97.1 & 85.7 & 95.2 & 100.0 & 79.5 \\
\midrule\midrule
Method & helmet0 & helmet1 & helmet2 & helmet3 & jar0 & phone & shelf0 & tap0 & tap1 & vase0 & vase1 \\
\midrule
BTF(RAW) & 55.3 & 34.9 & 60.2 & 52.6 & 42.0 & 56.3 & 16.4 & 52.5 & 57.3 & 53.1 & 54.9 \\
BTF(FPFH) & 57.1 & 71.9 & 54.2 & 44.4 & 42.4 & 67.1 & 60.9 & 56.0 & 54.6 & 34.2 & 21.9 \\
M3DM & 52.6 & 42.7 & 62.3 & 37.4 & 44.1 & 35.7 & 56.4 & 75.4 & 73.9 & 42.3 & 42.7 \\
PatchCore(FPFH) & 54.6 & 48.4 & 42.5 & 40.4 & 47.2 & 38.8 & 49.4 & 75.3 & 76.6 & 45.5 & 42.3 \\
PatchCore(PMAE) & 55.6 & 55.2 & 44.7 & 42.4 & 48.3 & 48.8 & 52.3 & 45.8 & 53.8 & 44.7 & 55.2 \\
CPMF & 55.5 & 58.9 & 46.2 & 52.0 & 61.0 & 50.9 & 68.5 & 35.9 & 69.7 & 45.1 & 34.5 \\
Reg3D-AD & 60.0 & 38.1 & 61.4 & 36.7 & 59.2 & 41.4 & 68.8 & 67.6 & 64.1 & 53.3 & 70.2 \\
Reg2Inv & 81.7 & 98.6 & 87.5 & 87.6 & 100.0 & 100.0 & 57.7 & 94.8 & 80.4 & 99.6 & 60.5 \\
PASDF & 81.2 & 93.8 & 76.5 & 84.6 & 100.0 & 100.0 & 71.3 & 88.2 & 79.3 & 100.0 & 92.9 \\
\midrule\midrule
Method & vase2 & vase3 & vase4 & vase5 & vase7 & vase8 & vase9 & \multicolumn{4}{|c}{Average} \\
\midrule
BTF(RAW) & 41.0 & 71.7 & 42.5 & 58.5 & 44.8 & 42.4 & 56.4 & \multicolumn{4}{|c}{49.3} \\
BTF(FPFH) & 54.6 & 69.9 & 51.0 & 40.9 & 51.8 & 66.8 & 26.8 & \multicolumn{4}{|c}{52.8} \\
M3DM & 73.7 & 43.9 & 47.6 & 31.7 & 65.7 & 66.3 & 66.3 & \multicolumn{4}{|c}{55.2} \\
PatchCore(FPFH) & 72.1 & 44.9 & 50.6 & 41.7 & 69.3 & 66.2 & 66.0 & \multicolumn{4}{|c}{56.8} \\
PatchCore(PMAE) & 74.1 & 46.0 & 51.6 & 57.9 & 65.0 & 66.3 & 62.9 & \multicolumn{4}{|c}{56.2} \\
CPMF & 58.2 & 58.2 & 51.4 & 61.8 & 39.7 & 52.9 & 60.9 & \multicolumn{4}{|c}{55.9} \\
Reg3D-AD & 60.5 & 65.0 & 50.0 & 52.0 & 46.2 & 62.0 & 59.4 & \multicolumn{4}{|c}{57.2} \\
Reg2Inv & 100.0 & 84.5 & 81.8 & 100.0 & 64.3 & 81.8 & 87.3 & \multicolumn{4}{|c}{86.1} \\
PASDF & 100.0 & 80.6 & 91.2 & 100.0 & 100.0 & 92.4 & 83.6 & \multicolumn{4}{|c}{90.0} \\
\bottomrule
\end{tabular}
}
\label{tab:asn_o_single}
\end{table*}

\begin{table*}[t]
\centering
\caption{Per-category P-AUROC (\%) on Anomaly-ShapeNet in the single-category setting.}
\resizebox{\linewidth}{!}{
\begin{tabular}{l|ccccccccccc}
\toprule
\multicolumn{12}{c}{P-AUROC($\uparrow$)} \\
\midrule
Method & ashtray0 & bag0 & bottle0 & bottle1 & bottle3 & bowl0 & bowl1 & bowl2 & bowl3 & bowl4 & bowl5 \\
\midrule
BTF(RAW) & 51.2 & 43.0 & 55.1 & 49.1 & 72.0 & 52.4 & 46.4 & 42.6 & 68.5 & 56.3 & 51.7 \\
BTF(FPFH) & 62.4 & 74.6 & 64.1 & 54.9 & 62.2 & 71.0 & 76.8 & 51.8 & 59.0 & 67.9 & 69.9 \\
M3DM & 57.7 & 63.7 & 66.3 & 63.7 & 53.2 & 65.8 & 66.3 & 69.4 & 65.7 & 62.4 & 48.9 \\
PatchCore(FPFH) & 59.7 & 57.4 & 65.4 & 68.7 & 51.2 & 52.4 & 53.1 & 62.5 & 32.7 & 72.0 & 35.8 \\
PatchCore(PMAE) & 49.5 & 67.4 & 55.3 & 60.6 & 65.3 & 52.7 & 52.4 & 51.5 & 58.1 & 50.1 & 56.2 \\
CPMF & 61.5 & 65.5 & 52.1 & 57.1 & 43.5 & 74.5 & 48.8 & 63.5 & 64.1 & 68.3 & 68.4 \\
Reg3D-AD & 69.8 & 71.5 & 88.6 & 69.6 & 52.5 & 77.5 & 61.5 & 59.3 & 65.4 & 80.0 & 69.1 \\
Reg2Inv & 78.5 & 99.1 & 99.5 & 84.9 & 81.7 & 98.3 & 82.8 & 82.2 & 76.1 & 78.8 & 82.4 \\
PASDF & 91.9 & 95.8 & 95.1 & 92.6 & 94.8 & 96.3 & 90.0 & 81.6 & 93.9 & 86.5 & 90.9 \\
\midrule\midrule
Method & bucket0 & bucket1 & cap0 & cap3 & cap4 & cap5 & cup0 & cup1 & eraser0 & headset0 & headset1 \\
\midrule
BTF(RAW) & 61.7 & 68.6 & 52.4 & 68.7 & 46.9 & 37.3 & 63.2 & 56.1 & 63.7 & 57.8 & 47.5 \\
BTF(FPFH) & 40.1 & 63.3 & 73.0 & 65.8 & 52.4 & 58.6 & 79.0 & 61.9 & 71.9 & 62.0 & 59.1 \\
M3DM & 69.8 & 69.9 & 53.1 & 60.5 & 71.8 & 65.5 & 71.5 & 55.6 & 71.0 & 58.1 & 58.5 \\
PatchCore(FPFH) & 45.9 & 57.1 & 47.2 & 65.3 & 59.5 & 79.5 & 65.5 & 59.6 & 81.0 & 58.3 & 46.4 \\
PatchCore(PMAE) & 58.6 & 57.4 & 54.4 & 48.8 & 72.5 & 54.5 & 51.0 & 85.6 & 37.8 & 57.5 & 42.3 \\
CPMF & 48.6 & 60.1 & 60.1 & 55.1 & 55.3 & 55.1 & 49.7 & 50.9 & 68.9 & 69.9 & 45.8 \\
Reg3D-AD & 61.9 & 75.2 & 63.2 & 71.8 & 81.5 & 46.7 & 68.5 & 69.8 & 75.5 & 58.0 & 62.6 \\
Reg2Inv & 61.0 & 85.5 & 86.1 & 94.5 & 86.4 & 97.0 & 79.8 & 88.1 & 98.0 & 94.6 & 97.0 \\
PASDF & 87.5 & 82.4 & 94.8 & 86.1 & 89.4 & 92.0 & 94.8 & 88.4 & 94.5 & 86.3 & 89.1 \\
\midrule\midrule
Method & helmet0 & helmet1 & helmet2 & helmet3 & jar0 & phone & shelf0 & tap0 & tap1 & vase0 & vase1 \\
\midrule
BTF(RAW) & 50.4 & 44.9 & 60.5 & 70.0 & 42.3 & 58.3 & 46.4 & 52.7 & 56.4 & 61.8 & 54.9 \\
BTF(FPFH) & 57.5 & 74.9 & 64.3 & 72.4 & 42.7 & 67.5 & 61.9 & 56.8 & 59.6 & 64.2 & 61.9 \\
M3DM & 59.9 & 42.7 & 62.3 & 65.5 & 54.1 & 35.8 & 55.4 & 65.4 & 71.2 & 60.8 & 60.2 \\
PatchCore(FPFH) & 54.8 & 48.9 & 45.5 & 73.7 & 47.8 & 48.8 & 61.3 & 73.3 & 76.8 & 65.5 & 45.3 \\
PatchCore(PMAE) & 58.0 & 56.2 & 65.1 & 61.5 & 48.7 & 88.6 & 54.3 & 85.8 & 54.1 & 67.7 & 55.1 \\
CPMF & 55.5 & 54.2 & 51.5 & 52.0 & 61.1 & 54.5 & 78.3 & 45.8 & 65.7 & 45.8 & 48.6 \\
Reg3D-AD & 60.0 & 62.4 & 82.5 & 62.0 & 59.9 & 59.9 & 68.8 & 58.9 & 74.1 & 54.8 & 60.2 \\
Reg2Inv & 92.5 & 90.6 & 89.1 & 95.6 & 98.2 & 99.2 & 63.2 & 91.8 & 86.9 & 98.0 & 70.5 \\
PASDF & 81.6 & 64.6 & 80.9 & 95.8 & 95.9 & 95.1 & 86.5 & 88.4 & 90.2 & 94.4 & 79.7 \\
\midrule\midrule
Method & vase2 & vase3 & vase4 & vase5 & vase7 & vase8 & vase9 & \multicolumn{4}{|c}{Average} \\
\midrule
BTF(RAW) & 40.3 & 60.2 & 61.3 & 58.5 & 57.8 & 55.0 & 56.4 & \multicolumn{4}{|c}{55.0} \\
BTF(FPFH) & 64.6 & 69.9 & 71.0 & 42.9 & 54.0 & 66.2 & 56.8 & \multicolumn{4}{|c}{62.8} \\
M3DM & 73.7 & 65.8 & 65.5 & 64.2 & 51.7 & 55.1 & 66.3 & \multicolumn{4}{|c}{61.6} \\
PatchCore(FPFH) & 72.1 & 43.0 & 50.5 & 44.7 & 69.3 & 57.5 & 66.3 & \multicolumn{4}{|c}{58.0} \\
PatchCore(PMAE) & 74.2 & 46.5 & 52.3 & 57.2 & 65.1 & 36.4 & 42.3 & \multicolumn{4}{|c}{57.7} \\
CPMF & 58.2 & 58.2 & 51.4 & 65.1 & 50.4 & 52.9 & 54.5 & \multicolumn{4}{|c}{57.3} \\
Reg3D-AD & 40.5 & 51.1 & 75.5 & 62.4 & 88.1 & 81.1 & 69.4 & \multicolumn{4}{|c}{66.8} \\
Reg2Inv & 99.7 & 84.4 & 92.7 & 87.9 & 86.3 & 93.4 & 97.1 & \multicolumn{4}{|c}{88.2} \\
PASDF & 95.6 & 86.8 & 89.9 & 91.5 & 95.9 & 90.9 & 86.3 & \multicolumn{4}{|c}{89.7} \\
\bottomrule
\end{tabular}
}
\label{tab:asn_p_single}
\end{table*}

\end{document}